\documentclass{article}

\usepackage[utf8]{inputenc}
\usepackage[english]{babel}
\usepackage{amsmath,amssymb,epsfig,amsthm}
\usepackage{graphicx}
\usepackage{comment}
\usepackage{array}
\usepackage{algorithm,algpseudocode}
\usepackage{enumerate}
\usepackage{algpseudocode}
\usepackage{xurl}
\usepackage{xargs}     
\usepackage{subcaption}
\usepackage{mwe}
\usepackage{mathrsfs}
\usepackage[pdftex,dvipsnames]{xcolor}  
\usepackage[colorinlistoftodos,prependcaption,textsize=tiny]{todonotes}
\usepackage{appendix}
\usepackage[margin=1in]{geometry} 
\usepackage{hyperref}
\usepackage{textalpha}
\usepackage{booktabs}
\hypersetup{hidelinks}

\newcommandx{\unsure}[2][1=]{\todo[linecolor=red,backgroundcolor=red!25,bordercolor=red,#1]{#2}}
\newcommandx{\change}[2][1=]{\todo[linecolor=blue,backgroundcolor=blue!25,bordercolor=blue,#1]{#2}}
\newcommandx{\info}[2][1=]{\todo[linecolor=OliveGreen,backgroundcolor=OliveGreen!25,bordercolor=OliveGreen,#1]{#2}}
\newcommandx{\improvement}[2][1=]{\todo[linecolor=Plum,backgroundcolor=Plum!25,bordercolor=Plum,#1]{#2}}
\newcommandx{\thiswillnotshow}[2][1=]{\todo[disable,#1]{#2}}

\allowdisplaybreaks[1]

\newtheorem{theorem}{Theorem}

\newtheorem{assumption}{Assumption}

\newtheorem{corollary}{Corollary}

\newtheorem{lemma}{Lemma}

\newtheorem{proposition}{Proposition}
\newtheorem{remark}{Remark}

\numberwithin{equation}{section}

\DeclareMathOperator{\Tr}{Tr}

\DeclareMathOperator{\diag}{diag}

\newcommand{\calL}{\ensuremath{\mathcal{L}}}

\newcommand{\GD}{\mathtt{GD}}
\newcommand{\GDr}{\mathtt{GD}_r}
\newcommand{\SpecGD}{\mathtt{SpecGD}}
\newcommand{\SpecGDr}{\mathtt{SpecGD}_r}

\newcommand{\prob}{\ensuremath{\mathbb{P}}}

\definecolor{asparagus}{rgb}{0.53, 0.66, 0.42}

\newcommand{\R}{\ensuremath{\mathbb{R}}}

\usepackage[round]{natbib}
\begin{document}

\title{When Does Row Normalization Help Spectral Gradient Descent? A Statistical Perspective}
\author{
Guillaume Braun \\ RIKEN AIP 
\and  Ichiro Hashimoto\\
  University of Toronto
\and
  Masaaki Imaizumi\\
  University of Tokyo, RIKEN AIP, Kyoto University
}

\date{\today}


\maketitle

\begin{abstract}
    Spectral gradient descent (SpecGD), an idealized version of the Muon optimizer, promotes spectrally balanced updates. However, their row norms can remain highly unequal, allowing a few neurons to dominate the update. This has motivated the addition of row normalization after polar decomposition, whose statistical consequences remain poorly understood. We investigate the effect of row normalization on SpecGD in a binary classification model with matrix-valued inputs, anisotropic noise, and corrupted labels. Comparing gradient descent and spectral gradient descent, with and without row normalization, we characterize the implicit biases of all four algorithms and derive effective signal-to-noise ratios that yield sufficient conditions for benign and catastrophic overfitting. Our results show that spectral normalization can improve generalization when the signal aligns with low-variance columns, whereas row normalization can be beneficial when the signal aligns with low-variance rows. Their combination can exploit both effects, but either normalization may also degrade generalization when the signal aligns with high-variance directions.
\end{abstract}

\section{Introduction}

The recent success of Muon~\citep{jordan2024muon} has highlighted the importance of exploiting the matrix structure of neural network parameters in optimization. By approximately orthogonalizing the gradient, Muon promotes updates with more balanced singular values, which can mitigate the effects of anisotropy~\citep{braun2026spectral}, ill-conditioning~\citep{ma2026preconditioning}, and improve learning under class imbalance~\citep{vasudeva2025muonsspectraldesignbenefits}. 

However, spectral equalization does not necessarily translate into balanced updates across neurons. For tall update matrices, orthogonalization enforces orthonormal columns but the row norms can remain highly unequal. Consequently, some neurons may receive substantially larger updates than others, potentially leading to uneven parameter utilization~\citep{li2026normuon,dewulf2026auroraleverageawarespectraloptimizer}. Row normalization addresses this imbalance by dividing each nonzero row by its Euclidean norm, thereby controlling the relative magnitudes of neuron-wise updates.

This idea has recently motivated several practical optimizers for large-scale neural network training. NorMuon~\citep{li2026normuon} applies row-wise rescaling after Muon’s orthogonalization. Experiments on large language models report improvements in training efficiency over Muon. Alternatively, RMNP~\citep{deng2026rmnp} replaces orthogonalization with direct row-wise normalization of the momentum matrix, substantially reducing computational overhead while maintaining competitive optimization performance. These developments highlight the practical interest in row normalization, either as an alternative to or in combination with spectral orthogonalization.

Despite these empirical improvements, the statistical role of row normalization remains poorly understood. Indeed, row-wise rescaling generally alters the spectral structure induced by orthogonalization, and more balanced neuron-wise updates do not necessarily lead to better generalization. This raises a fundamental question:
\begin{center}
\textit{When does row normalization improve the generalization of spectral gradient descent, and when does it hurt?}
\end{center}

Recent work by \citet{kim2026geometrygeneralizationrownormalization} has shown that row-normalized gradient methods can achieve exponentially smaller population errors than spectral gradient methods in high-dimensional multiclass classification. However, both methods achieve vanishing population error as the dimension grows, with the difference lying in the rate of decay. This advantage is attributed to row normalization preserving population decision-boundary directions that spectral normalization may distort. Moreover, their analysis does not address how row normalization interacts with spectral orthogonalization.

In contrast, we study the combined effects of row normalization and spectral orthogonalization in binary classification with matrix-valued inputs, anisotropic noise, and corrupted labels. We show that row normalization favors signals aligned with low-variance row directions, whereas spectral orthogonalization favors alignment with low-variance column directions. Their composition is sensitive to both, and can therefore improve or degrade generalization relative to either normalization alone. Depending on the signal's orientation and strength, each of GD, SpecGD, and their row-normalized variants can outperform the other three, with outcomes ranging from benign to catastrophic overfitting.

\subsection{Our Contributions} 
Our main contributions are summarized as follows.
\begin{itemize}

    \item \textbf{Statistical insight: the role of signal--noise alignment.} We highlight how the effect of signal--noise alignment on generalization depends on the optimizer. GD can remain largely insensitive to this alignment, even when it substantially changes the intrinsic difficulty of classification. In contrast, row normalization favors signals aligned with low-variance rows, spectral normalization favors low-variance columns, and their combination can benefit from both.

    \item \textbf{Generalization guarantees.} We identify an effective signal-to-noise ratio for each of the four algorithms and establish sufficient conditions for benign and catastrophic overfitting in terms of these quantities. Our results show that adding row normalization after spectral orthogonalization can change the population risk from nearly zero to nearly $1/2$, or vice versa, despite both algorithms interpolating the same corrupted training labels. Numerical experiments illustrate these generalization reversals and show how the relative performance of the four algorithms depends on signal--noise alignment.

    \item \textbf{Directional convergence of row-normalized SpecGD.} As a key step in our analysis, we establish the directional convergence of row-normalized SpecGD. Unlike the other three algorithms, its limiting direction does not admit a norm-based max-margin characterization. Instead, we characterize it through a variational inequality for the normalized exponential-loss weights. Under suitable conditions, we prove that this inequality has a unique solution and that the learned linear classifier converges in direction to the one determined by this solution.
\end{itemize}

\subsection{Related Work}

\paragraph{Row normalization and spectral optimization.}
Row normalization has been explored as an alternative to spectral
orthogonalization~\citep{glentis2026memoryefficient,deng2026rmnp,
xu2026widthscalingneuraloptimizers}, or combined with other matrix
normalization techniques~\citep{scetbon2025gradient,li2026normuon,
dewulf2026auroraleverageawarespectraloptimizer}.
More recently, \citet{chang2026muoneqbalancingorthogonalizationlightweight} investigate row and column
normalization before spectral orthogonalization to improve the
conditioning of Newton--Schulz iterations.
Existing theoretical studies address convergence guarantees and
width scaling~\citep{deng2026rmnp,xu2026widthscalingneuraloptimizers},
while \citet{zhang2026rownormalizationpuzzlemuon} identify a
worst-case convergence penalty for post-orthogonalization row
normalization.
Closest to our work,
\citet{kim2026geometrygeneralizationrownormalization}
establish generalization advantages of row-normalized methods over
Muon and Adam in high-dimensional multiclass classification.
They also investigate the effects of covariance anisotropy and
alignment on the relative performance of these methods.
However, their main asymptotic results yield vanishing population
risk for all algorithms, and their analysis does not address
the combination of row and spectral normalization.
In contrast, we identify how noise heterogeneity and signal
alignment determine whether post-orthogonalization row normalization
leads to benign or catastrophic overfitting.

\paragraph{Implicit bias.}
On separable data, gradient descent converges in direction toward the Euclidean max-margin classifier~\citep{soudry2024implicitbiasgradientdescent}, while more general optimization geometries induce different implicit biases~\citep{gunasekar18a}. For matrix-valued classifiers, \citet{fan2025implicitbiasspectraldescent} establish spectral-norm margin maximization for SpecGD, while \citet{kim2026geometrygeneralizationrownormalization} obtain a corresponding row-$\ell_{2,\infty}$ max-margin characterization for row-normalized GD. More recently, \citet{wu2026spectralfrobeniusmuonloses} show that finite-step Newton--Schulz orthogonalization with positive stabilization can instead induce a Frobenius max-margin bias, albeit under restrictive learning-rate conditions. However, max-margin characterizations do not necessarily identify the direction selected by the dynamics when the max-margin solution is nonunique. Building on a primal-dual perspective related to \citet{ji2021characterizing}, \citet{braun2026overfittingspectralgradientdescent} address this issue for SpecGD through an analysis of the normalized loss-weight dynamics, allowing them to characterize the selected direction and its generalization.

\paragraph{Benign overfitting.}
The generalization of interpolating classifiers depends critically on the statistical structure of the signal and noise. For high-dimensional linear classification, previous studies have investigated the roles of signal strength, covariance structure, and label corruption~\citep{chatterji2021finitesample,cao21,wang2022binary,hashimoto2026universalitybenignoverfittingbinary,tsigler2025benignoverfittinggeometryridge}. Related phenomena have also been studied in neural networks and attention models~\citep{frei2023benignoverfitting,hashimoto2026directional,xu2025rethinking,magen2025benign}. Beyond data geometry, the norm used to select an interpolating solution can also affect generalization, as investigated by \citet{barzilai2026benignoverfittinggeneralnorms} in linear regression. For matrix-valued classification, \citet{braun2026overfittingspectralgradientdescent} show that the organization of sample-specific perturbations across singular directions can reverse the generalization ordering of GD and SpecGD. Our work instead investigates how noise anisotropy and signal alignment determine the generalization effects of post-orthogonalization row normalization.


\section{Statistical Framework}\label{sec:framework}

\paragraph{Data model.}
We consider a binary matrix classification problem defined as follows. For each sample $i=1,\ldots,n$, we draw independent labels $y_i\in\{-1,+1\}$ uniformly at random. The observed labels $\tilde y_i$ are obtained by independently flipping the sign of $y_i$ with probability $\rho\in(0,1/2)$. The matrix covariates $X_i\in\R^{m\times d}$ are generated according to
\[
X_i=y_iS+\lambda A^{1/2}Z_iB^{1/2},
\]
where $S\in\R^{m\times d}$ is a deterministic signal matrix of rank $r\leq\min(m,d)$, $\lambda>0$ controls the global noise level, and $Z_i\in\R^{m\times d}$ have independent standard Gaussian entries. The matrices $Z_i$ are independent across samples and
independent of the labels and label flips. The positive definite diagonal matrices $A=\diag(a_1,\ldots,a_m)$ and $B=\diag(b_1,\ldots,b_d)$ encode heterogeneous noise levels across rows and columns, respectively. We further impose the normalization $\Tr(A)=m$ and $\Tr(B)=d$. We will focus our study on the highly asymmetric setting where $m\gg d$.

\paragraph{Classifier and training.}We consider the matrix linear classifier
$f_W(X)=\langle W,X\rangle_F$, where
$W\in\R^{m\times d}$, and minimize the empirical
exponential loss
\[
\mathcal L(W)
=
\frac{1}{n}\sum_{i=1}^n
\exp\!\left(-\tilde y_i\langle W,X_i\rangle_F\right).
\]
Let $\mathcal P(G)=G[(G^\top G)^\dagger]^{1/2}$
denote the polar factor of $G$, where $\dagger$
denotes the Moore--Penrose pseudoinverse. Let $\mathcal R$
denote row normalization, defined by
\[
[\mathcal R(G)]_{j,:}
=
\frac{G_{j,:}}{\|G_{j,:}\|_2}
\]
for every nonzero row, with zero rows left unchanged.
The four algorithms are defined respectively by
\begin{align}
W_{k+1}^{\mathrm{\GD}}
&=W_k^{\mathrm{\GD}}
-\eta_k\nabla\mathcal L(W_k^{\mathrm{\GD}}),
\\
W_{k+1}^{\mathrm{\GDr}}
&=W_k^{\mathrm{\GDr}}
-\eta_k\mathcal R(\nabla\mathcal L(W_k^{\mathrm{\GDr}})),\\
W_{k+1}^{\mathrm{\SpecGD}}
&=W_k^{\mathrm{\SpecGD}}
-\eta_k\mathcal P(\nabla\mathcal L(W_k^{\mathrm{\SpecGD}})),
\\
W_{k+1}^{\mathrm{\SpecGDr}}
&=W_k^{\mathrm{\SpecGDr}}
-\eta_k\mathcal R(\mathcal P(
\nabla\mathcal L(W_k^{\mathrm{\SpecGDr}}))),
\end{align}
for $k=0,1,2,\ldots$, with stepsizes
$(\eta_k)_{k\geq 0}$ and initialization $W_0=0$ for all four
algorithms. As in \cite{braun2026overfittingspectralgradientdescent}, we make the following assumption on the stepsizes.

\begin{assumption}
\label{ass:stepsize}
The positive stepsizes $(\eta_k)_{k\geq0}$ satisfy $\eta_k\downarrow0$ and
$\tau_k:=\sum_{t<k}\eta_t\to\infty$.
\end{assumption}

\paragraph{Risk.}
We evaluate the fit to the training data through the
misclassification rate computed using the corrupted labels,
\[
\widehat{ R}_n(W)
=
\frac{1}{n}\sum_{i=1}^n
\mathbf 1\left\{
\tilde y_i\langle W,X_i\rangle_F\leq 0
\right\}.
\]
A classifier is said to interpolate the training set when
$\widehat{ R}_n(W)=0$.
To assess its generalization performance, we consider an
independent test pair $(X,y)$ with an uncorrupted label
and define the population risk
\begin{equation}
\label{eq:population-risk}
   R(W)
=
\prob\left(
y\langle W,X\rangle_F\leq 0
\right) = \Phi\left(
-\frac{\langle W,S\rangle_F}
{\lambda\|A^{1/2}WB^{1/2}\|_F}
\right) = \Phi(-T(W)) 
\end{equation}
where $\Phi$ is the standard Gaussian CDF. The empirical error is evaluated
against the noisy training labels, while the population
risk concerns prediction of the true labels.

\section{How Normalization Shapes Generalization: Numerical Insights}
\label{sec:xp}

We introduce an experimental setting to isolate the
effect of signal alignment with the noise covariance
structure on generalization. We then exhibit regimes
in which each of the four algorithms outperforms
the others.

\paragraph{Experimental setting.}
We set $n=100$, $d=256$, $r=4$, $\rho=0.25$,
and $\lambda=1$. We run each algorithm for
$T=10^6$ iterations with step sizes
$\eta_k=10^{-4}/\sqrt{k+1}$.
We consider covariance matrices $A$ and $B$ with a three-block structure corresponding to low, intermediate,
and high noise variance:
\[
A=
\begin{pmatrix}
a_{\mathrm L}I_{m_{\mathrm L}} & 0 & 0\\
0 & a_{\mathrm M}I_{m_{\mathrm M}} & 0\\
0 & 0 & a_{\mathrm H}I_r
\end{pmatrix},
\qquad
B=
\begin{pmatrix}
b_{\mathrm L}I_{d_{\mathrm L}} & 0 & 0\\
0 & b_{\mathrm M}I_{d_{\mathrm M}} & 0\\
0 & 0 & b_{\mathrm H}I_r
\end{pmatrix},
\]
where $m_{\mathrm M}=m-m_{\mathrm L}-r$ and
$d_{\mathrm M}=d-d_{\mathrm L}-r$.
The intermediate variances $a_{\mathrm M}$ and
$b_{\mathrm M}$ are determined by
$\operatorname{Tr}(A)=m$ and
$\operatorname{Tr}(B)=d$.

Let $P_{A,\mathrm L}$ and $P_{B,\mathrm L}$
denote the projections onto the low-variance
eigenspaces of $A$ and $B$, respectively.
We define the row and column signal alignments as
\[
\alpha=
\frac{\|P_{A,\mathrm L}S\|_F^2}{\|S\|_F^2},
\qquad
\beta=
\frac{\|SP_{B,\mathrm L}\|_F^2}{\|S\|_F^2}.
\]
To control these alignments independently,
we construct rank-$r$ signals
\[
S_{\alpha,\beta}
=\frac{s}{\sqrt r}
\left(\sqrt{\alpha}U_{\mathrm L}
+\sqrt{1-\alpha}U_{\mathrm H}\right)
\left(\sqrt{\beta}V_{\mathrm L}
+\sqrt{1-\beta}V_{\mathrm H}\right)^\top,
\]
where $U_{\mathrm L},U_{\mathrm H}$ and
$V_{\mathrm L},V_{\mathrm H}$ are random
orthonormal frames supported on the corresponding
low- and high-variance eigenspaces of $A$ and $B$.
This construction satisfies
$\|S_{\alpha,\beta}\|_F^2=s^2$ for all
$(\alpha,\beta)\in[0,1]^2$.

\paragraph{Effect of signal alignment.}
We first fix $m=1536$,
$m_{\mathrm L}=\lfloor0.15m\rfloor$,
$d_{\mathrm L}=\lfloor0.15d\rfloor$,
$a_{\mathrm L}=0.03$, $b_{\mathrm L}=0.02$,
$a_{\mathrm H}=b_{\mathrm H}=12$, and $s^2=160$.
We vary
$(\alpha,\beta)\in\{0,0.25,0.5,0.75,1\}^2$,
keeping all other parameters fixed.

\begin{figure*}[t!]
    \centering
    \includegraphics[width=\textwidth]
    {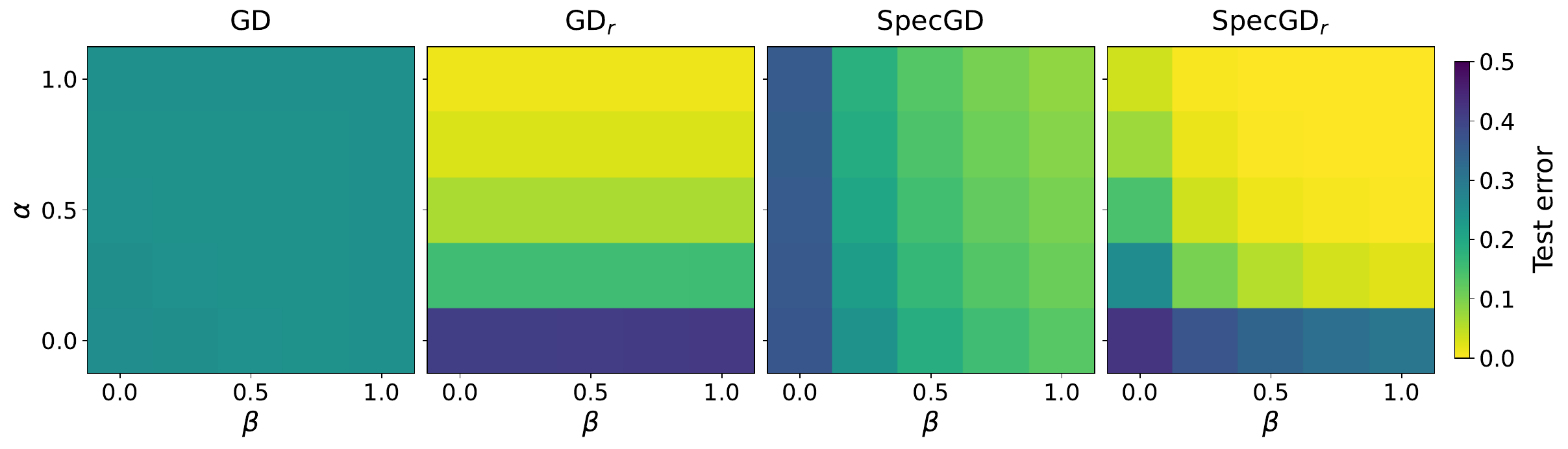}
    \caption{
    Test error as a function of row ($\alpha$)
    and column ($\beta$) signal alignment.
    }
    \label{fig:alignment}
\end{figure*}

Figure~\ref{fig:alignment} shows that the four
algorithms exhibit markedly different sensitivities
to signal alignment.
The test error of $\GD$ remains nearly unchanged
as either $\alpha$ or $\beta$ increases.
By contrast, $\GDr$ benefits substantially
from increasing row alignment $\alpha$, while
remaining relatively insensitive to column
alignment $\beta$.
The opposite behavior is observed for $\SpecGD$,
whose test error decreases primarily with increasing
$\beta$.
Finally, $\SpecGDr$ benefits from increasing
either alignment parameter, achieving its lowest
test error when both are large.

These observations highlight the complementary
effects of row and spectral normalization.
Row normalization favors signals aligned with
low-variance row directions, whereas spectral
normalization favors low-variance column directions.

\paragraph{Generalization reversals.}
We next demonstrate that each algorithm can outperform
the other three under suitable signal configurations.
We consider $m=4096$,
$m_{\mathrm L}=\lfloor0.5m\rfloor$,
$d_{\mathrm L}=\lfloor0.15d\rfloor$,
$(a_{\mathrm L},a_{\mathrm H})=(0.03,20)$,
and $(b_{\mathrm L},b_{\mathrm H})=(0.02,8.6)$.
We examine the four extreme signal alignments
$(\alpha,\beta)\in\{0,1\}^2$, with the signal
strengths specified in Table~\ref{tab:comparison}.

When the signal is aligned with high-variance
directions along both dimensions, $\GD$ performs best.
Alignment with low-variance rows alone favors $\GDr$,
whereas alignment with low-variance columns alone
favors $\SpecGD$.
When the signal is aligned with low-variance directions
along both dimensions, $\SpecGDr$ achieves the lowest
test error.

\begin{table}[t]
    \centering
    \begin{tabular}{ccc|cccc}
        \toprule
        $\alpha$ & $\beta$ & $s^2$
        & $\GD$ & $\GDr$ & $\SpecGD$ & $\SpecGDr$ \\
        \midrule
        0 & 0 & 1100
        & \textbf{0.0382} & 0.2868 & 0.1637 & 0.3154 \\
        1 & 0 & 110
        & 0.3951 & \textbf{0.0269} & 0.4453 & 0.1515 \\
        0 & 1 & 450
        & 0.1449 & 0.3846 & \textbf{0.0561} & 0.2840 \\
        1 & 1 & 50
        & 0.4517 & 0.1638 & 0.2894 & \textbf{0.0012} \\
        \bottomrule
    \end{tabular}
    \caption{
    Test errors for different signal alignments
    and strengths, demonstrating generalization
    reversals among the four algorithms.
    }
    \label{tab:comparison}
\end{table}

These reversals demonstrate that neither row nor
spectral normalization is uniformly beneficial:
depending on signal alignment, either operation
can substantially improve or deteriorate generalization.

\section{Theoretical Analysis}\label{sec:main_res}

We now provide a theoretical explanation of the
experimental observations in Section~\ref{sec:xp}.
We first establish that all four algorithms interpolate
the training data. We then characterize their limiting
directions, with particular emphasis on $\SpecGDr$.
Finally, we derive generalization guarantees that
explain the different regimes observed experimentally.

\subsection{Interpolation}

We first show that, under linear separability and a
sufficiently small initial stepsize, all four algorithms
interpolate the training data after finitely many iterations. Let $\Delta_n=\lbrace p\in \R^n_+: p^\top \mathbf 1=1\rbrace$.
\begin{proposition}
\label{prop:interpolation}
Suppose that the training data are linearly separable,
$W_0=0$, and Assumption~\ref{ass:stepsize} holds.
Let $\gamma:=\min_{p\in\Delta_n}
\left\|\sum_{i=1}^n p_i\tilde y_iX_i\right\|_F>0$ and $M:=\max_{i\in[n]}\|X_i\|_F$.
If $\eta_0<
\min\left\{\frac1{M^2},
\frac{\gamma}{mM^2}\right\},$
then, for every $k$ such that $\tau_k>
2\max\left\{
\frac{n-1}{\gamma^2},
\frac{\log n}{\gamma}
\right\},$
all four algorithms interpolate the training data, i.e., $\widehat{\mathcal R}_n(W_k^{\mathcal A})=0$ for $\mathcal A\in
\{\GD,\GDr,\SpecGD,\SpecGDr\}.$
\end{proposition}

The proof follows standard exponential-loss descent
arguments for separable data~\citep{gunasekar18a}.
For $\SpecGDr$, the key additional observation is that
row normalization of the polar factor does not decrease
its alignment with the negative gradient.
The proof is deferred to Appendix~\ref{app:interpolation}.

\subsection{Directional Convergence}

For $\GD$, $\GDr$, and $\SpecGD$, existing implicit-bias results~\citep{gunasekar18a,
kim2026geometrygeneralizationrownormalization,
fan2025implicitbiasspectraldescent} 
characterize the limiting directions through the
following max-margin problems:
\[
\begin{aligned}
W_{\GD}^{\star}
&= \operatorname*{arg\,max}_{\|W\|_F\le 1}
\min_{i\in[n]}\langle W,\tilde y_i X_i\rangle_F,\\
W_{\GDr}^{\star}
&\in \operatorname*{arg\,max}_{\|W\|_{2,\infty}\le 1}
\min_{i\in[n]}\langle W,\tilde y_i X_i\rangle_F,\\
W_{\SpecGD}^{\star}
&\in \operatorname*{arg\,max}_{\|W\|_{\mathrm{op}}\le 1}
\min_{i\in[n]}\langle W,\tilde y_i X_i\rangle_F,
\end{aligned}
\]
where $\|W\|_{2,\infty}=\max_{j\in[m]}\|W_{j,:}\|_2$. In general, the max-margin problems associated with the spectral or $||.||_{2, \infty}$ norms may admit multiple solutions. Therefore, margin convergence alone does not guarantee directional convergence. Under Assumption~\ref{ass:generalization-regime}, we establish uniqueness of these maximizers with high probability, thereby obtaining directional convergence. 
The details are given in Appendix~\ref{app:generalization}.

For $\SpecGDr$, the combination of spectral and row
normalization does not directly admit a
max-margin formulation (see Proposition~\ref{lem:specgdr-no-max-margin} in the appendix). We instead establish directional
convergence through an equilibrium of the normalized
exponential-loss weights.

For $u\in\mathbb R^n$, define $H_i= \tilde y_i X_i$,
$H(u)=\sum_{i=1}^n u_iHi$ and
$Y(u)=\lambda^{-1}H(u)B^{-1/2}$.
Let $\widetilde H_i=A^{-1/4}\tilde y_iX_iB^{-1/4}$
and $K_r=(\langle\widetilde H_i,\widetilde H_j\rangle_F)_{i,j\in[n]}$.
Finally, for $p\in\Delta_n=\lbrace p\in \R^n_+: p^\top \mathbf 1=1\rbrace$, define
$g_i(p)=\langle\tilde y_iX_i,
\mathcal R(\mathcal P(H(p)))\rangle_F$.

\begin{proposition}
\label{prop:specgdr-direction}
Suppose that $m\ge d$ and
Assumption~\ref{ass:stepsize} holds.
Assume that, for some $\varepsilon\in[0,1/16]$
and every $u\in\mathbb R^n$,
\begin{align}
\left\|
\frac{Y(u)^\top Y(u)}{m}
-\|u\|_2^2I_d
\right\|_{\mathrm{op}}
&\le\varepsilon\|u\|_2^2, \label{eq:4.1}
\\
\max_{j\in[m]}
\left|
\frac{\|Y(u)_{j,:}\|_2^2}{da_j}
-\|u\|_2^2
\right|
&\le\varepsilon\|u\|_2^2.\label{eq:4.2}
\end{align}
If additionally $\varepsilon\sqrt{\kappa_r}\le1/64$,
where $\kappa_r$ is the condition number of $K_r$,
then there exists a unique $p^\star\in\Delta_n$
satisfying for all $p\in \Delta_n$ the variational inequality
\[
\langle g(p^\star),p-p^\star\rangle\ge0.
\]
Moreover, the iterates of $\SpecGDr$ converge in direction: $\frac{W_k}{\tau_k}\longrightarrow
W_{\SpecGDr}^\star:=\mathcal R(\mathcal P(H(p^\star))).$
\end{proposition}

\begin{remark} Proposition~\ref{prop:specgdr-direction} is deterministic. We will show later that conditions \eqref{eq:4.1} and \eqref{eq:4.2} are satisfied w.h.p. under Assumption~\ref{ass:generalization-regime}. 
\end{remark}

\begin{proof}[Proof sketch.]
The key observation is that, under the Gram conditions
\eqref{eq:4.1} and \eqref{eq:4.2}, the margin increments
satisfy $g(p)\approx
\frac{K_rp}{\lambda\sqrt d\,\|p\|_2}.$
By controlling its
derivatives and the approximation error, we establish strong monotonicity of a rescaled version of $g$, which guarantees
uniqueness of the equilibrium $p^\star$.
A KL-divergence argument then shows that the
normalized exponential-loss weights converge to
$p^\star$, yielding the claimed directional convergence.
The complete proof is given in
Appendix~\ref{app:implicit_bias}.
\end{proof}

\subsection{Generalization Properties}

We now examine how the limiting directions affect
generalization. Since the population risk
in~\eqref{eq:population-risk} is invariant under
positive rescaling of $W$, directional convergence implies $R(W_k^{\mathcal A})
\longrightarrow R(W_{\mathcal A}^\star).$
Generalization therefore depends on the balance
between the signal score
$\langle W_{\mathcal A}^\star,S\rangle_F$
and the test-noise variance
$\lambda^2\|A^{1/2}W_{\mathcal A}^\star
B^{1/2}\|_F^2$. 
This balance depends on the normalization
operations applied to the gradient, as captured by
the following algorithm-dependent effective
signal-to-noise ratios.

\paragraph{Effective signal-to-noise ratios.}
Let $\mu=1-2\rho$,  and define
\begin{align}
\Theta_{\GD}
&=
\frac{\mu\|S\|_F^2}
{\lambda\sqrt{
\mu^2\|A^{1/2}SB^{1/2}\|_F^2
+\frac{\lambda^2}{n}
\operatorname{Tr}(A^2)\operatorname{Tr}(B^2)}},
\label{eq:snr-gd-main}\\
\Theta_{\GDr}
&=
\frac{\mu\|A^{-1/4}S\|_F^2}
{\lambda\sqrt{
\mu^2\|SB^{1/2}\|_F^2
+\frac{\lambda^2m}{n}\operatorname{Tr}(B^2)}},
\label{eq:snr-gdr-main}\\
\Theta_{\SpecGD}
&=
\frac{\mu\|SB^{-1/4}\|_F^2}
{\lambda\sqrt{
\mu^2\|A^{1/2}S\|_F^2
+\frac{\lambda^2d}{n}\operatorname{Tr}(A^2)}},
\label{eq:snr-specgd-main}\\
\Theta_{\SpecGDr}
&=
\frac{\mu\sqrt n\,
\|A^{-1/4}SB^{-1/4}\|_F^2}
{\lambda^2\sqrt{md}}.
\label{eq:snr-specgdr-main}
\end{align}

For the generalization analysis, we impose the following
conditions on the covariance matrices, signal, and
problem dimensions. For $\delta\in(0,1/4)$, write
$s=\|S\|_F$ and $h_\delta=n+\log(64m/\delta)$.

\begin{assumption}
\label{ass:generalization-regime}
Let $K\ge1$ and $r\ge1$ be fixed constants.
Suppose that $m\ge d$, $\operatorname{rank}(S)\le r$,
 $K^{-1}I_m\preceq A\preceq KI_m,$ and $K^{-1}I_d\preceq B\preceq KI_d.$
Assume further that $n\ge C_0\log(64/\delta)$,
and that
\begin{equation}
\label{eq:signal-row-spread}
\max_{j\in[m]}\|S_{j,:}\|_2^2
\le \frac{d}{m}s^2,
\end{equation}
and
\begin{equation}
\label{eq:signal-strength-window}
C_0\left(
\frac dn+\frac{m h_\delta^2}{nd}
\right)
\le \frac{s^2}{\lambda^2}
\le c_0\frac mn,
\end{equation}
where $c_0,C_0>0$ are constants depending only
on $K$, $r$, and $\rho$.
\end{assumption}

Condition~\eqref{eq:signal-row-spread} prevents the
signal from being excessively concentrated in a few
rows, allowing us to control the effect of row
normalization.
The two bounds in~\eqref{eq:signal-strength-window}
serve different purposes.
The upper bound ensures that the signal remains a small
perturbation of the noise in the training Gram matrices,
allowing us to characterize the limiting directions
of the algorithms.
The lower bound ensures that the signal contribution
to the limiting classifiers can be estimated accurately
relative to the stochastic fluctuations.
Importantly, this does not require the signal to dominate
the test noise, allowing our analysis to capture both
benign and catastrophic overfitting.

\begin{theorem}
\label{thm:generalization}
There exist constants $c_0,C_0>0$, depending only
on $K,r,\rho$, such that the following holds.
Suppose that Assumption~\ref{ass:generalization-regime}
holds with these constants, and that the initialization
and stepsize conditions of
Proposition~\ref{prop:interpolation} are satisfied.
Then there exist universal constants $c,C>0$
such that, with probability at least $1-\delta$,
the following implications hold simultaneously
for every $\mathcal A\in
\{\GD,\GDr,\SpecGD,\SpecGDr\}$
and every $\eta\in(0,1/4)$:
\begin{enumerate}
\item 
If $\Theta_{\mathcal A}
\ge C\sqrt{\log(1/\eta)}$, then $\lim_{k\to\infty} R(W_k^{\mathcal A})
= R(W_{\mathcal A}^\star)\le\eta.$

\item 
If $\Theta_{\mathcal A}\le c\eta$, then $\left|
\lim_{k\to\infty} R(W_k^{\mathcal A})
-\frac12
\right|\le\eta.$
\end{enumerate}
\end{theorem}

{\color{black}
 \begin{corollary}
 Suppose that the assumptions of Theorem~\ref{thm:generalization} hold along a sequence $n,m,d\to\infty$ and $\delta\to 0$.
Then, w.h.p., the iterates of every
algorithm $\mathcal A\in\{\GD,\GDr,\SpecGD,\SpecGDr\}$
 interpolate the training data and the following hold:
     \begin{enumerate}
         \item \textbf{Benign overfitting.}
    If $\Theta_{\mathcal A}\to\infty$, then $\lim_{k\to\infty} R(W_k^{\mathcal A})
    = R(W_{\mathcal A}^\star)
    \xrightarrow{\mathbb P} 0.$
    \item \textbf{Catastrophic overfitting.}
    If $\Theta_{\mathcal A}\to 0$, then $    \lim_{k\to\infty} R(W_k^{\mathcal A})
    = R(W_{\mathcal A}^\star)
    \xrightarrow{\mathbb P} \frac12.$
     \end{enumerate}
 \end{corollary}
}

\begin{proof}[Proof sketch]
For $\GD$, $\GDr$, and $\SpecGD$, the analysis follows
from their max-margin characterizations. Concentration
of the corresponding Gram matrices allows us to control
the optimal dual weights and estimate the signal and
noise contributions to the limiting classifiers.

For $\SpecGDr$, we first verify that the conditions of
Proposition~\ref{prop:specgdr-direction} hold with high
probability. Combining the resulting strong monotonicity
with concentration of $K_r$, we show that the unique
equilibrium satisfies
$\sqrt n\|p^\star-n^{-1}\mathbf 1\|_2
\le (1-2\rho)/8$.
Consequently, the weighted signal contribution remains
of order $(1-2\rho)\sqrt n$.

We then use the uniform Gram concentration bounds to
control the row and spectral normalization factors,
together with the stochastic contributions to the
limiting classifier. This yields
\[
\begin{aligned}
\langle W_{\SpecGDr}^\star,S\rangle_F
&\asymp
\frac{(1-2\rho)\sqrt n}{\lambda\sqrt d}
\|A^{-1/4}SB^{-1/4}\|_F^2,\\
\|A^{1/2}W_{\SpecGDr}^\star B^{1/2}\|_F
&\asymp \sqrt m.
\end{aligned}
\]
Hence, $T(W_{\SpecGDr}^\star)\asymp
\Theta_{\SpecGDr}$.
Together with the corresponding estimates for
the other three algorithms, this establishes
$T(W_{\mathcal A}^\star)\asymp\Theta_{\mathcal A}$
for all four algorithms.
The generalization guarantees then follow from
$R(W)=\Phi(-T(W))$ and directional convergence.
Complete proofs are given in
Appendix~\ref{app:generalization}.
\end{proof}

We next show how the effective SNRs explain the alignment sensitivity and generalization reversals observed in Section~\ref{sec:xp}.

\begin{remark}[Sensitivity to signal alignment]
\label{rem:alignment-sensitivity}
Fix $A$, $B$, and $s=\|S\|_F$, and vary the
orientation of the signal.
Under Assumption~\ref{ass:generalization-regime},
the signal-dependent variance terms in the denominators
of the effective SNRs are negligible compared with
the fitted-noise contributions. Consequently,
writing $\mu=1-2\rho$, we have
\[
\begin{aligned}
\Theta_{\GD}
&\approx
\frac{\mu\sqrt n\,\|S\|_F^2}
{\lambda^2\sqrt{\operatorname{Tr}(A^2)
\operatorname{Tr}(B^2)}},\\[2mm]
\Theta_{\GDr}
&\approx
\frac{\mu\sqrt n\,\|A^{-1/4}S\|_F^2}
{\lambda^2\sqrt{m\operatorname{Tr}(B^2)}},\\[2mm]
\Theta_{\SpecGD}
&\approx
\frac{\mu\sqrt n\,\|SB^{-1/4}\|_F^2}
{\lambda^2\sqrt{d\operatorname{Tr}(A^2)}},\\[2mm]
\Theta_{\SpecGDr}
&\approx
\frac{\mu\sqrt n\,\|A^{-1/4}SB^{-1/4}\|_F^2}
{\lambda^2\sqrt{md}}.
\end{aligned}
\]
Since the denominators are independent of signal
alignment, these expressions show that $\GD$ is
approximately insensitive to signal orientation,
whereas $\GDr$ and $\SpecGD$ favor alignment with
low-variance row and column directions, respectively.
Their combination favors low-variance alignment
along both dimensions, explaining the patterns
observed in Figure~\ref{fig:alignment}.
\end{remark}

\begin{remark}[Generalization reversals] There exist model settings where each of
$\GD$, $\GDr$, $\SpecGD$, and $\SpecGDr$
can be the only algorithm among the four to achieve
small population risk. To construct such examples, consider the three-block covariance structure of
Section~\ref{sec:xp}, with
$a_{\mathrm L}=b_{\mathrm L}=K^{-1}$,
$a_{\mathrm H}=b_{\mathrm H}=K$, and
$m_{\mathrm L}=m_{\mathrm H}=m/K^2$,
$d_{\mathrm L}=d_{\mathrm H}=d/K^2$,
where the intermediate variances satisfy the
trace constraints.
Let $m=d^2$ and consider the signals
$S_{\alpha,\beta}$ from Section~\ref{sec:xp}. Let $\mu=1-2\rho,$ and for each $(\alpha,\beta)\in\{0,1\}^2$, choose
the signal strength $s_{\alpha,\beta}^{\,2}
=
\frac{\lambda^2\sqrt{md}}{\mu\sqrt n}
K^{1/4-(\alpha+\beta)/2}$. Since $\operatorname{Tr}(A^2)\asymp m$ and
$\operatorname{Tr}(B^2)\asymp d$, the effective SNRs
have the following orders, with constants independent
of $K$:
    \[
\begin{array}{c|cccc}
(\alpha,\beta)
& \GD & \GDr & \SpecGD & \SpecGDr
\\ \hline
(0,0)
& \boldsymbol{K^{1/4}}
& K^{-1/4}
& K^{-1/4}
& K^{-3/4}
\\
(1,0)
& K^{-1/4}
& \boldsymbol{K^{1/4}}
& K^{-3/4}
& K^{-1/4}
\\
(0,1)
& K^{-1/4}
& K^{-3/4}
& \boldsymbol{K^{1/4}}
& K^{-1/4}
\\
(1,1)
& K^{-3/4}
& K^{-1/4}
& K^{-1/4}
& \boldsymbol{K^{1/4}}
\end{array}
\]

Consequently, for any fixed $\eta\in(0,1/4)$,
first choose $K$ sufficiently large, and then
$n,d$ sufficiently large so that
Assumption~\ref{ass:generalization-regime} holds.
Theorem~\ref{thm:generalization} then guarantees,
with probability at least $1-\delta$, population
risk at most $\eta$ for the algorithm with the
bold entry and at least $1/2-\eta$ for each of
the other three.
\end{remark}

\section{Discussion}

Our analysis shows that row and spectral normalization
induce different generalization biases depending on
the alignment between the predictive signal and the
noise covariance structure. Spectral normalization
favors signals aligned with low-variance column
directions, while row normalization favors
low-variance row directions. Their combination can
improve generalization beyond either operation alone,
but can also substantially deteriorate it.
In particular, balancing the row norms of
spectrally normalized updates does not necessarily
improve generalization.

Our results concern linear classifiers with
anisotropic Gaussian noise, exact polar and row
normalization, and vanishing stepsizes.
Extending the analysis to stochastic gradients,
momentum, approximate polar updates, and fixed
stepsizes remains an open problem.
Another important direction is understanding
whether the same alignment-dependent effects
persist in nonlinear neural-network models.

\paragraph{AI Use Statement.}
We used generative AI tools to assist with mathematical derivations and proof checking, numerical code development, and manuscript editing. All AI-assisted outputs, including mathematical claims and experimental results, were independently verified by the authors, who take full responsibility for the final content of the paper.

\newpage
\bibliography{references}

\newpage
\appendix

\section{Interpolation of the data}\label{app:interpolation}

For $\GD$, the interpolation result follows from the
standard analysis of the exponential loss
\citep{ji2021characterizing}.
We extend this argument to the normalized algorithms
by establishing suitable alignment bounds between
their update directions and the negative gradient.
For $\GDr$ and $\SpecGD$, these bounds follow from
norm duality \citep{gunasekar18a}.
For $\SpecGDr$, we show that row normalization of the
polar factor preserves sufficient alignment.
We provide a self-contained proof below.

\begin{proof}[Proof of Proposition~\ref{prop:interpolation}]
Recall that $H_i=\tilde y_iX_i$, with $\|H_i\|_F\le M$, and for $p=(p_1, \ldots, p_n)\in \Delta_n$ define
\[
p_i(W)=
\frac{e^{-\langle W,H_i\rangle_F}}
{\sum_{j=1}^n e^{-\langle W,H_j\rangle_F}},
\qquad
H(p)=\sum_{i=1}^n p_iH_i.
\]
By linear separability, there exists $W_{\mathrm{sep}}$ such that $\|W_{\mathrm{sep}}\|_F=1$
and  $\langle W_{\mathrm{sep}},H_i\rangle_F>0$
for every $i$. Hence
\[
\gamma:=\min_{p\in\Delta_n}\|H(p)\|_F
\ge \min_{i\in[n]}
\langle W_{\mathrm{sep}},H_i\rangle_F>0.
\]
To simplify the notation, let us write $L_k=\calL(W_k)$, $p_k=p(W_k)$,
and $G_k=H(p_k)$.

\paragraph{Descent inequality.}
Recall that
$\nabla\log\calL(W)=-H(p(W))$.
Moreover, for any $V$,
\[
\begin{aligned}
D^2\log\calL(W)[V,V]
=\sum_{i=1}^n p_i(W)\langle H_i,V\rangle_F^2-
\left(\sum_{i=1}^n
p_i(W)\langle H_i,V\rangle_F\right)^2&\le \sum_{i=1}^n
p_i(W)\|H_i\|_F^2\|V\|_F^2\le M^2\|V\|_F^2.
\end{aligned}
\]
Consequently, Taylor–Lagrange's theorem at order two yields, for any $\eta\ge0$,
\begin{equation}
\label{eq:interpolation-descent}
\log\frac{\calL(W+\eta V)}{\calL(W)}
\le
-\eta\langle H(p(W)),V\rangle_F
+\frac{\eta^2M^2}{2}\|V\|_F^2.
\end{equation}

\paragraph{Alignment of normalized updates.}
For $\mathcal A\in\{\GDr,\SpecGD,\SpecGDr\}$,
write $W_{k+1}=W_k+\eta_kV_k$.
Since $-\nabla\calL(W_k)=L_kG_k$ and both
normalization maps are invariant under positive rescaling,
the update direction is given by
\[
V_k=
\begin{cases}
\mathcal R(G_k), & \mathcal A=\GDr,\\
\mathcal P(G_k), & \mathcal A=\SpecGD,\\
\mathcal R(\mathcal P(G_k)), & \mathcal A=\SpecGDr.
\end{cases}
\]
We show that, in all three cases,
\begin{equation}
\label{eq:interpolation-normalized-condition}
\langle G_k,V_k\rangle_F\ge\gamma,
\qquad
\|V_k\|_F^2\le m.
\end{equation}

The norm bound follows directly from
$\|\mathcal R(H)\|_F^2\le m$ and
$\|\mathcal P(H)\|_F^2\le m$ for any matrix $H$.
For $\GDr$ and $\SpecGD$, the alignment bound follows from
\[
\langle G_k,\mathcal R(G_k)\rangle_F
=\|G_k\|_{2,1}\ge\|G_k\|_F,
\qquad
\langle G_k,\mathcal P(G_k)\rangle_F
=\|G_k\|_*\ge\|G_k\|_F.
\]

For $\SpecGDr$, set
$P_k=\mathcal P(G_k)$ and
$Q_k=(G_k^\top G_k)^{1/2}$, so that
$G_k=P_kQ_k$.
Since $Q_k\succeq0$ and
$\|P_k\|_{\mathrm{op}}\le1$, we have, for every row $j$, $\|(P_k)_{j,:}\|_2\le1$ and $\langle (G_k)_{j,:},(P_k)_{j,:}\rangle
=(P_k)_{j,:}Q_k(P_k)_{j,:}^\top\ge0.$
Consequently, row normalization cannot decrease
the alignment:
\begin{equation}
\label{eq:interpolation-specgdr-alignment}
\begin{aligned}
\langle G_k,\mathcal R(P_k)\rangle_F
&=\sum_{j:\,\|(P_k)_{j,:}\|_2>0}
\frac{\langle (G_k)_{j,:},(P_k)_{j,:}\rangle}
{\|(P_k)_{j,:}\|_2}\ge\langle G_k,P_k\rangle_F
=\|G_k\|_*\ge\|G_k\|_F.
\end{aligned}
\end{equation}
Since $\|G_k\|_F\ge\gamma$, the alignment bound
in~\eqref{eq:interpolation-normalized-condition}
holds for all three algorithms.

\paragraph{Loss decay and interpolation.}
For $\mathcal A\in\{\GDr,\SpecGD,\SpecGDr\}$,
the descent inequality~\eqref{eq:interpolation-descent}
and the bounds~\eqref{eq:interpolation-normalized-condition}
give
\[
\log\frac{L_{k+1}}{L_k}
\le -\eta_k\gamma+\frac{\eta_k^2mM^2}{2}
\le -\frac{\gamma}{2}\eta_k,
\]
where the last inequality follows from
$\eta_k\le\eta_0<\gamma/(mM^2)$.
Summing over $k$ and using $L_0=1$ yields $\calL(W_k^{\mathcal A})
\le e^{-\gamma\tau_k/2}.$

For $\GD$, we have $W_{k+1}=W_k+\eta_kL_kG_k$.
Applying~\eqref{eq:interpolation-descent} gives
\[
\log\frac{L_{k+1}}{L_k}
\le
-\eta_kL_k\|G_k\|_F^2
\left(1-\frac{\eta_kM^2L_k}{2}\right).
\]
Since $L_0=1$ and $\eta_kM^2<1$, induction
shows that $L_k\le1$ for all $k$. Hence,
using $\|G_k\|_F\ge\gamma$, we obtain
\[
\log\frac{L_{k+1}}{L_k}
\le-\frac{\gamma^2}{2}\eta_kL_k,
\qquad
\frac1{L_{k+1}}-\frac1{L_k}
\ge\frac{\gamma^2}{2}\eta_k,
\]
where the second inequality follows from $e^x\ge1+x$.
Summing gives $\calL(W_k^{\GD})
\le
\left(1+\frac{\gamma^2}{2}\tau_k\right)^{-1}.$

Finally, $\calL(W)<1/n$ implies
$\langle W,H_i\rangle_F>0$ for every $i$,
and therefore $\widehat{\mathcal R}_n(W)=0$.
The preceding bounds show that all four algorithms
interpolate whenever $\tau_k>
2\max\left\{
\frac{n-1}{\gamma^2},
\frac{\log n}{\gamma}
\right\}.$

\end{proof}

\section{Impossibility of a max-margin characterization for $\SpecGDr$}

\begin{proposition}
\label{lem:specgdr-no-max-margin}
Suppose that $m>d\geq 2$. There exists no norm $N$ on
$\mathbb R^{m\times d}$ such that
\[
\frac{\mathcal R(\mathcal P(G))}
{N(\mathcal R(\mathcal P(G)))}
\in
\operatorname*{arg\,max}_{N(W)\leq 1}
\langle G,W\rangle_F
\]
for every full-column-rank matrix
$G\in\mathbb R^{m\times d}$ with nonzero rows.
\end{proposition}

\begin{proof}
Suppose, by contradiction, that such a norm $N$ exists.
For any two admissible matrices $G_a$ and $G_b$, let
$T_a=\mathcal R(\mathcal P(G_a))$ and
$T_b=\mathcal R(\mathcal P(G_b))$.
By assumption, $T_a/N(T_a)$ maximizes
$\langle G_a,W\rangle_F$ over the unit ball of $N$.
Since $N(T_b/N(T_b))=1$, optimality implies
\[
\frac{\langle G_a,T_a\rangle_F}{N(T_a)}
\geq
\frac{\langle G_a,T_b\rangle_F}{N(T_b)}.
\]
In particular, if
$\langle G_a,T_b\rangle_F>\langle G_a,T_a\rangle_F>0$,
then necessarily $N(T_a)<N(T_b)$.
The idea of the proof is to construct two matrices
$G_a$ and $G_b$ such that
\[
\begin{aligned}
\langle G_a,T_b\rangle_F
&>\langle G_a,T_a\rangle_F>0,\\
\langle G_b,T_a\rangle_F
&>\langle G_b,T_b\rangle_F>0.
\end{aligned}
\]
The corresponding optimality conditions would then imply
both $N(T_a)<N(T_b)$ and $N(T_b)<N(T_a)$,
yielding a contradiction.

\paragraph{Construction.}
Let $r=m-d$. For $t\in(0,1)$, define
\[
Q_t=
\begin{pmatrix}
t/\sqrt{2} & 1/\sqrt{2} & 0\\
t/\sqrt{2} & -1/\sqrt{2} & 0\\
\sqrt{(1-t^2)/r}\,\mathbf{1}_r & 0 & 0\\
0 & 0 & I_{d-2}
\end{pmatrix}
\in\mathbb R^{m\times d},
\]
where the identity block is omitted if $d=2$.
By construction, $Q_t^\top Q_t=I_d$ and all its rows
are nonzero. Let $T_t=\mathcal R(Q_t)$.

We exploit the fact that rescaling the columns of
$Q_t$ by positive scalars preserves its polar factor
but may change its row directions.
For distinct $s,t\in(0,1)$, define
\[
G_{s,t}=Q_sD_{s,t},
\qquad
D_{s,t}=\operatorname{diag}(t/s,1,\ldots,1).
\]
Since $Q_s^\top Q_s=I_d$ and $D_{s,t}$ is positive
definite, we have
\[
\mathcal P(G_{s,t})
=Q_sD_{s,t}(D_{s,t}^2)^{-1/2}
=Q_s,
\]
and consequently $\mathcal R(\mathcal P(G_{s,t}))=T_s.$

On the other hand, by construction of $D_{s,t}$,
the first two rows of $G_{s,t}$ coincide with those
of $Q_t$, and the remaining rows are positive multiples
of the corresponding rows of $Q_t$. Thus, $\mathcal R(G_{s,t})=\mathcal R(Q_t)=T_t.$

\paragraph{Comparison of the update directions.}
Since every row of $T_s$ has unit Euclidean norm,
the Cauchy--Schwarz inequality yields
\[
\begin{aligned}
\langle G_{s,t},T_s\rangle_F
&=\sum_{j=1}^m
\langle (G_{s,t})_{j,:},(T_s)_{j,:}\rangle< \sum_{j=1}^m\|(G_{s,t})_{j,:}\|_2=\langle G_{s,t},T_t\rangle_F,
\end{aligned}
\]
where the last equality follows from
$T_t=\mathcal R(G_{s,t})$.
The inequality is strict since equality would require
$T_s=\mathcal R(G_{s,t})=T_t$, which is impossible
for $s\neq t$.
Moreover, corresponding nonzero entries of $G_{s,t}$
and $T_s$ have the same sign, so that
$\langle G_{s,t},T_s\rangle_F>0$.
Hence,
\[
\langle G_{s,t},T_t\rangle_F
>
\langle G_{s,t},T_s\rangle_F>0.
\]

\paragraph{Contradiction.}
Fix distinct $a,b\in(0,1)$ and let
$G_a=G_{a,b}$ and $G_b=G_{b,a}$.
By construction, their $\SpecGDr$ update directions
are $T_a$ and $T_b$, respectively, and
\[
\begin{aligned}
\langle G_a,T_b\rangle_F
&>\langle G_a,T_a\rangle_F>0,\\
\langle G_b,T_a\rangle_F
&>\langle G_b,T_b\rangle_F>0.
\end{aligned}
\]
As shown at the beginning of the proof, these
inequalities imply both $N(T_a)<N(T_b)$ and
$N(T_b)<N(T_a)$, a contradiction.
\end{proof}

\begin{remark}
Proposition~\ref{lem:specgdr-no-max-margin} rules out a norm-based max-margin characterization of
$\SpecGDr$. Indeed, consider a training dataset consisting
of a single observation $H_1=G$. By the positive
scale invariance of $\mathcal R$ and $\mathcal P$,
the iterates satisfy
\[
W_k=W_0+\tau_k\mathcal R(\mathcal P(G)).
\]
Since $\tau_k\to\infty$, for any norm $N$, we have
\[
\frac{W_k}{N(W_k)}
\longrightarrow
\frac{\mathcal R(\mathcal P(G))}
{N(\mathcal R(\mathcal P(G)))}.
\]
A norm-based max-margin characterization valid for
all linearly separable datasets would therefore require
\[
\frac{\mathcal R(\mathcal P(G))}
{N(\mathcal R(\mathcal P(G)))}
\in
\operatorname*{arg\,max}_{N(W)\leq1}
\langle G,W\rangle_F
\]
for every admissible $G$, which is ruled out by
Proposition~\ref{lem:specgdr-no-max-margin}.
\end{remark}

\section{Directional convergence and implicit bias}\label{app:implicit_bias}

We first recall the existing implicit bias characterization of $\GD$, $\GDr$, and $\SpecGD$. Then, we establish directional convergence of $\SpecGDr$ using a dynamical approach.

\subsection{Existing Max-Margin Characterizations}
\label{app:existing-implicit-bias}
We first recall the implicit biases of $\GD$, $\GDr$, and $\SpecGD$,
which follow from existing results for linearly separable data.

\paragraph{Gradient descent.}
By \citet[Theorem~5]{gunasekar18a},
under the stepsize conditions of Proposition~\ref{prop:interpolation},
GD converges in direction to
\[
W_{\GD}^\star =
\arg\max_{\|W\|_F\leq 1}
\min_{i\in[n]}\langle W,H_i\rangle_F.
\]

\paragraph{Row-normalized gradient descent.}
By \citet[Proposition~B.14]{kim2026geometrygeneralizationrownormalization},
under Assumption~A1, every accumulation point of the
normalized iterates of GDr satisfies
\[
W_{\GDr}^\star \in
\arg\max_{\|W\|_{2,\infty}\leq 1}
\min_{i\in[n]}\langle W,H_i\rangle_F,
\]
where
$\|W\|_{2,\infty}=\max_{j\in[m]}\|W_{j,:}\|_2$.

\paragraph{Spectral gradient descent.}
Similarly, \citet[Theorem~3]{fan2025implicitbiasspectraldescent}
establish that, under Assumption~A1, every accumulation
point of the normalized iterates of SpecGD satisfies
\[
W_{\SpecGD}^\star \in
\arg\max_{\|W\|_{\mathrm{op}}\leq 1}
\min_{i\in[n]}\langle W,H_i\rangle_F.
\]

For $\GDr$ and $\SpecGD$, uniqueness of the max-margin
solutions is not guaranteed in general. We will show uniqueness later to characterize the generalization properties of the algorithms.

\subsection{Directional convergence of $\SpecGDr$}
\label{app:specgdr-direction}

We prove Proposition~\ref{prop:specgdr-direction} by studying
how the normalized exponential-loss weights evolve, following
the loss-weight approach of \citet{ji2021characterizing}
and \citet{braun2026overfittingspectralgradientdescent}.
We first give a convergence criterion for these weights,
then verify it under the Gram assumptions.
Throughout this subsection, $W_k=W_k^{\SpecGDr}$ and
$\tau_k=\sum_{t=0}^{k-1}\eta_t$.

\paragraph{Loss-weight dynamics.}
 For $p=(p_1, \ldots, p_n)\in \Delta_n$ let $p_{i,k}=p_i(W_k)$ and define
\[
\mathcal V(p):=\mathcal R(\mathcal P(H(p))),
\qquad
g_i(p):=\langle H_i,\mathcal V(p)\rangle_F,
\qquad
g(p)=(g_1(p),\ldots,g_n(p)).
\]
Since $-\nabla\calL(W_k)=\calL(W_k)H(p_k)$ and both
normalization maps are invariant under positive rescaling,
\[
W_{k+1}=W_k+\eta_k\mathcal V(p_k).
\]
The update rule then implies the following
recursion for the loss weights:
\begin{equation}
\label{eq:specgdr-weight-recursion}
p_{i,k+1}
=
\frac{p_{i,k}e^{-\eta_k g_i(p_k)}}
{\sum_{j=1}^n p_{j,k}e^{-\eta_k g_j(p_k)}}.
\end{equation}

\paragraph{Variational inequality characterization.}
We characterize the limiting loss weights through the
variational inequality
\begin{equation}
\label{eq:specgdr-equilibrium}
\langle g(p^\star),p-p^\star\rangle\ge0,
\qquad p\in\Delta_n.
\end{equation}
This generalizes the first-order optimality conditions
of the convex dual max-margin problems associated with
$\GD$, $\GDr$, and $\SpecGD$, for which $g$ is a
gradient of the dual objective.
For $\SpecGDr$, no corresponding convex potential is known. The following lemma establishes existence and
uniqueness of a solution to this variational inequality, as well as convergence of the loss weights, under a
strong monotonicity condition.

\begin{lemma}
\label{lem:dir_cv}
Suppose that $g$ is continuous on $\Delta_n$ and that
$F(p)=c(p)g(p)$ is strongly monotone for some function
$0<c(p)\le c_+<\infty$. That is, there exists $\nu>0$
such that
\[
\langle F(p)-F(q),p-q\rangle
\ge\nu\|p-q\|_2^2,
\qquad p,q\in\Delta_n.
\]
If $\eta_k>0$, $\eta_k\to0$, and
$\sum_k\eta_k=\infty$, then there exists a unique
$p^\star\in\Delta_n$ satisfying~\eqref{eq:specgdr-equilibrium}.
Moreover, $p_k\to p^\star$. Then, if $\mathcal V$
is continuous at $p^\star$, we obtain $\frac{W_k}{\tau_k}\longrightarrow\mathcal V(p^\star).$
\end{lemma}

\begin{proof}
We first establish existence and uniqueness of a solution
to~\eqref{eq:specgdr-equilibrium}.
Since $g$ is continuous, Brouwer's theorem guarantees
that the map
$p\mapsto\Pi_{\Delta_n}(p-g(p))$
has a fixed point $p^\star$, where $\Pi_{\Delta_n}$
denotes Euclidean projection onto $\Delta_n$.
By the characterization of Euclidean projection,
$p^\star$ satisfies~\eqref{eq:specgdr-equilibrium}.
Since $c(p)>0$, this condition is unchanged when
$g$ is replaced by $F$.
If $q^\star$ is another solution, strong monotonicity
gives
\[
\nu\|p^\star-q^\star\|_2^2
\le
\langle F(p^\star)-F(q^\star),p^\star-q^\star\rangle
\le0,
\]
which implies $p^\star=q^\star$.

We now show that $p_k$ converges to this unique solution.
The key observation is that strong monotonicity and
\eqref{eq:specgdr-equilibrium} imply, for every
$p\in\Delta_n$,
\[
\begin{aligned}
\langle g(p),p-p^\star\rangle
&=\frac{1}{c(p)}
\langle F(p),p-p^\star\rangle\ge\frac{\nu}{c_+}\|p-p^\star\|_2^2.
\end{aligned}
\]
Thus, $g$ has a strictly positive
alignment with $p-p^\star$, which will yield a
descent inequality for the KL divergence.
Let $D_k=D_{\mathrm{KL}}(p^\star\|p_k)
=\sum_{i:p_i^\star>0}
p_i^\star\log\frac{p_i^\star}{p_{i,k}}$ and define $\beta=\frac{\nu}{c_+},$ $C=\frac12\max_{p\in\Delta_n}\|g(p)\|_\infty^2.$
By the weight recursion~\eqref{eq:specgdr-weight-recursion},
\[
D_{k+1}-D_k
=
\eta_k\langle p^\star,g(p_k)\rangle
+\log\sum_{i=1}^n
p_{i,k}e^{-\eta_k g_i(p_k)}.
\]
Using the inequality~\eqref{eq:interpolation-descent} we have
\[
\log\sum_{i=1}^n p_{i,k}e^{-\eta_k g_i(p_k)}
\le
-\eta_k\langle p_k,g(p_k)\rangle
+C\eta_k^2.
\]
Combining these two inequalities yields
\begin{equation}
\label{eq:specgdr-kl-drift}
D_{k+1}
\le
D_k-\beta\eta_k\|p_k-p^\star\|_2^2
+C\eta_k^2.
\end{equation}

It remains to show that this inequality implies
$D_k\to0$.
Fix $\delta>0$.
By continuity of
$D_{\mathrm{KL}}(p^\star\|\cdot)$ at $p^\star$,
there exists $r>0$ such that $D_k\ge\delta
\quad\Longrightarrow
\|p_k-p^\star\|_2\ge r.$
Since $\eta_k\to0$, for all sufficiently large $k$,
\eqref{eq:specgdr-kl-drift} implies
\[
D_{k+1}\le D_k-\frac{\beta r^2}{2}\eta_k
\qquad\text{whenever }D_k\ge\delta.
\]
As $\sum_k\eta_k=\infty$ and $D_k\ge0$,
the sequence must eventually fall below $\delta$.
Moreover, once it does, it cannot subsequently exceed $\delta+C\sup_{t\ge N}\eta_t^2,$
where $N$ can be chosen arbitrarily large.
Indeed, $D_k$ decreases whenever $D_k\ge\delta$,
and otherwise increases by at most $C\eta_k^2$.
Consequently, $\limsup_{k\to\infty}D_k\le\delta.$

Since $\delta>0$ is arbitrary, $D_k\to0$.
Pinsker's inequality then yields
\[
\|p_k-p^\star\|_1^2\le2D_k\longrightarrow0.
\]

Finally, continuity of $\mathcal V$ at $p^\star$
implies $\mathcal V(p_k)\to\mathcal V(p^\star)$.
Since $\tau_k=\sum_{t<k}\eta_t\to\infty$,
the update recursion gives
\[
\frac{W_k}{\tau_k}
=
\frac{W_0}{\tau_k}
+\frac1{\tau_k}
\sum_{t=0}^{k-1}\eta_t\mathcal V(p_t)
\longrightarrow\mathcal V(p^\star).
\]
\end{proof}

\begin{proof}[Proof of Proposition~\ref{prop:specgdr-direction}]
We apply Lemma~\ref{lem:dir_cv} to the rescaled map $F(p)=\lambda\sqrt d\,\|p\|_2\,g(p).$
Our main task is to prove that $F$ is strongly monotone
on $\Delta_n$. More precisely, we show that for all $p\in \Delta_n$ and $z\in \R^n$
\[
\langle z,\mathrm DF(p)[z]\rangle
\ge \frac12 z^\top K_{\mathrm r}z,
\]
which implies strong monotonicity since
$K_{\mathrm r}\succ0$.

\paragraph{Approximation of $F$.}
We show that $F$ is a perturbation of the linear map
$p\mapsto K_{\mathrm r}p$.
For $p\ne0$ and $j\in[m]$, define
\[
Q(p)=\frac{Y(p)^\top Y(p)}{m\|p\|_2^2},
\qquad
v_j(p)=\frac{Y(p)_{j,:}}{\sqrt{da_j}\,\|p\|_2}.
\]
By~\eqref{eq:4.1} and~\eqref{eq:4.2},
\begin{equation}
\label{eq:specgdr-gram-bounds}
(1-\varepsilon)I_d
\preceq Q(p)\preceq(1+\varepsilon)I_d,
\qquad
1-\varepsilon\le\|v_j(p)\|_2^2\le1+\varepsilon.
\end{equation}
In particular, $H(p)$ has full column rank for every
$p\ne0$. Since
$p^\top K_{\mathrm r}p=\|\widetilde H(p)\|_F^2$,
this also implies $K_{\mathrm r}\succ0$.

We first consider the spectral normalization.
Let $U(p)=\mathcal P(H(p))$.
Since
\[
H(p)^\top H(p)
=\lambda^2m\|p\|_2^2
B^{1/2}Q(p)B^{1/2},
\]
the polar-factor formula gives
\[
U(p)=
\frac{A^{1/4}\widetilde H(p)M(p)B^{-1/4}}
{\lambda\sqrt m\,\|p\|_2},
\]
where
\[
M(p)=B^{1/4}
\bigl(B^{1/2}Q(p)B^{1/2}\bigr)^{-1/2}B^{1/4}.
\]
Thus $M(p)$ captures the correction induced by spectral
normalization, with $M(p)=I_d$ when $Q(p)=I_d$.

Next, to express row normalization, observe that
\[
U(p)U(p)^\top
=\frac{Y(p)Q(p)^{-1}Y(p)^\top}
{m\|p\|_2^2}.
\]
Hence the squared norm of row $j$ is $\|U(p)_{j,:}\|_2^2
=\frac{da_j}{m}\ell_j(p),$ where $\ell_j(p)=v_j(p)Q(p)^{-1}v_j(p)^\top$.
By~\eqref{eq:specgdr-gram-bounds},
\begin{equation}
\label{eq:specgdr-leverage}
\frac{1-\varepsilon}{1+\varepsilon}
\le\ell_j(p)\le
\frac{1+\varepsilon}{1-\varepsilon}.
\end{equation}
Thus every row of $U(p)$ is nonzero, and we can write
\[
\mathcal R(U(p))
=\sqrt{\frac md}\,A^{-1/2}E(p)U(p),
\]
where $E(p)=\operatorname{diag}
\bigl(\ell_1(p)^{-1/2},\ldots,
\ell_m(p)^{-1/2}\bigr).$
The matrix $E(p)$ therefore captures the correction
to the reference row norms $\sqrt{da_j/m}$.

Combining the two normalization operations yields
\[
\mathcal V(p)=
\frac{
A^{-1/4}E(p)\widetilde H(p)M(p)B^{-1/4}
}{
\lambda\sqrt d\,\|p\|_2
}.
\]
We hence obtain
\begin{equation}
\label{eq:specgdr-field-factorization}
F_i(p)=
\left\langle\widetilde H_i,\,
E(p)\widetilde H(p)M(p)\right\rangle_F.
\end{equation}

It remains to control the matrices $E$ and $M$.
The bounds on $Q(p)$ imply
\[
(1+\varepsilon)^{-1/2}I_d
\preceq M(p)\preceq
(1-\varepsilon)^{-1/2}I_d.
\]
Together with~\eqref{eq:specgdr-leverage}
and $\varepsilon\le1/16$, this gives
\begin{equation}
\label{eq:specgdr-factor-bounds}
\begin{gathered}
\|E(p)-I_m\|_{\mathrm{op}}
+\|M(p)-I_d\|_{\mathrm{op}}
\le C\varepsilon,\\
\|E(p)\|_{\mathrm{op}},
\ \|M(p)\|_{\mathrm{op}}\le2,
\qquad
\lambda_{\min}(E(p))
\lambda_{\min}(M(p))\ge\frac34,
\end{gathered}
\end{equation}
for a universal constant $C>0$.

Consequently,~\eqref{eq:specgdr-field-factorization}
implies
\[
\|F(p)-K_{\mathrm r}p\|_2
\le C\varepsilon\lambda_{\max}(K_{\mathrm r})
\|p\|_2.
\]

\paragraph{Derivative bounds.}
To establish strong monotonicity of $F$, we control
the derivatives of the normalization factors $E(p)$
and $M(p)$. Fix $p\ne0$ and $z\in\mathbb R^n$, and let $z_\perp=z-\frac{\langle p,z\rangle}{\|p\|_2^2}p.$
Since $Q$ and $v_j$ are invariant under positive
rescaling of $p$, their derivatives vanish in the
direction $p$. By linearity of directional derivatives,
\[
\mathrm DQ(p)[z]=\mathrm DQ(p)[z_\perp],
\qquad
\mathrm Dv_j(p)[z]=\mathrm Dv_j(p)[z_\perp].
\]
Hence
\[
\begin{aligned}
\mathrm DQ(p)[z]
&=\frac{Y(z_\perp)^\top Y(p)
+Y(p)^\top Y(z_\perp)}
{m\|p\|_2^2},\\
\mathrm Dv_j(p)[z]
&=\frac{Y(z_\perp)_{j,:}}
{\sqrt{da_j}\,\|p\|_2}.
\end{aligned}
\]
Applying~\eqref{eq:4.1} and~\eqref{eq:4.2}
to $p/\|p\|_2+z_\perp/\|z_\perp\|_2$ and $p/\|p\|_2-z_\perp/\|z_\perp\|_2$ gives
\[
\begin{aligned}
\|\mathrm DQ(p)[z]\|_{\mathrm{op}}
&\le2\varepsilon\frac{\|z\|_2}{\|p\|_2},\\
|\langle v_j(p),\mathrm Dv_j(p)[z]\rangle|
&\le\varepsilon\frac{\|z\|_2}{\|p\|_2},\\
\|\mathrm Dv_j(p)[z]\|_2
&\le\sqrt{1+\varepsilon}
\frac{\|z\|_2}{\|p\|_2}.
\end{aligned}
\]

We first bound $\mathrm DE(p)[z]$.
Differentiating $\ell_j=v_jQ^{-1}v_j^\top$ gives
\[
\begin{aligned}
\mathrm D\ell_j(p)[z]
={}&2\,\mathrm Dv_j(p)[z]Q(p)^{-1}v_j(p)^\top-v_j(p)Q(p)^{-1}\mathrm DQ(p)[z]
Q(p)^{-1}v_j(p)^\top.
\end{aligned}
\]
Writing
$Q(p)^{-1}=I_d+(Q(p)^{-1}-I_d)$ and using $\|Q(p)^{-1}-I_d\|_{\mathrm{op}}
\le\frac{\varepsilon}{1-\varepsilon}$
we obtain
\[
|\mathrm D\ell_j(p)[z]|
\le7\varepsilon\frac{\|z\|_2}{\|p\|_2},
\]
since $\varepsilon\le1/16$.
Using $E_{jj}(p)=\ell_j(p)^{-1/2}$ and 
\eqref{eq:specgdr-leverage} yields
\begin{equation}
\label{eq:specgdr-de}
\|\mathrm DE(p)[z]\|_{\mathrm{op}}
\le5\varepsilon\frac{\|z\|_2}{\|p\|_2}.
\end{equation}

Next, we bound $\mathrm DM(p)[z]$.
The matrix function $Q\mapsto B^{1/4}
(B^{1/2}QB^{1/2})^{-1/2}B^{1/4}$
is order reversing and homogeneous of degree $-1/2$.
Since $Q(p)\succeq(1-\varepsilon)I_d$, setting
$a=\|\mathrm DQ(p)[z]\|_{\mathrm{op}}/(1-\varepsilon)$
gives
\[
-aQ(p)\preceq\mathrm DQ(p)[z]\preceq aQ(p).
\]
Order reversal and homogeneity therefore imply
\[
-\frac a2M(p)
\preceq\mathrm DM(p)[z]\preceq\frac a2M(p).
\]
Using~\eqref{eq:specgdr-gram-bounds} and the bound on
$\mathrm DQ(p)[z]$, we conclude that
\begin{equation}
\label{eq:specgdr-dm}
\|\mathrm DM(p)[z]\|_{\mathrm{op}}
\le\frac{\|\mathrm DQ(p)[z]\|_{\mathrm{op}}}
{2(1-\varepsilon)^{3/2}}
\le2\varepsilon\frac{\|z\|_2}{\|p\|_2}.
\end{equation}

\paragraph{Strong monotonicity.}
We now establish strong monotonicity of $F$ using
the derivative bounds obtained above.
By~\eqref{eq:specgdr-field-factorization}
and the linearity of $\widetilde H$, we have
\[
\langle z,\mathrm DF(p)[z]\rangle
=
\left\langle\widetilde H(z),
\mathrm D\bigl(E(p)\widetilde H(p)M(p)\bigr)[z]
\right\rangle_F.
\]
The product rule gives
\[
\begin{split}
\mathrm D\bigl(E(p)\widetilde H(p)M(p)\bigr)[z]
={}&E(p)\widetilde H(z)M(p)+\mathrm DE(p)[z]\widetilde H(p)M(p)+E(p)\widetilde H(p)\mathrm DM(p)[z].
\end{split}
\]
By~\eqref{eq:specgdr-factor-bounds}, the contribution
of the first term satisfies
\[
\langle\widetilde H(z),
E(p)\widetilde H(z)M(p)\rangle_F
\ge\frac34\|\widetilde H(z)\|_F^2.
\]
The contribution of the remaining two terms
is bounded, using~\eqref{eq:specgdr-factor-bounds},
\eqref{eq:specgdr-de}, and~\eqref{eq:specgdr-dm}, by
\[
14\varepsilon\frac{\|z\|_2}{\|p\|_2}
\|\widetilde H(z)\|_F\|\widetilde H(p)\|_F.
\]
Since $\|\widetilde H(u)\|_F^2=u^\top K_{\mathrm r}u$,
\[
\frac{\|z\|_2}{\|p\|_2}
\|\widetilde H(z)\|_F\|\widetilde H(p)\|_F
\le\sqrt{\kappa_{\mathrm r}}\,z^\top K_{\mathrm r}z,
\]
where
$\kappa_{\mathrm r}
=\lambda_{\max}(K_{\mathrm r})/
\lambda_{\min}(K_{\mathrm r})$.
Combining these estimates and using
$\varepsilon\sqrt{\kappa_{\mathrm r}}\le1/64$
yields
\[
\langle z,\mathrm DF(p)[z]\rangle
\ge
\left(\frac34-14\varepsilon\sqrt{\kappa_{\mathrm r}}\right)
z^\top K_{\mathrm r}z
\ge\frac12z^\top K_{\mathrm r}z.
\]

Integrating along the segment joining
$p,q\in\Delta_n$ gives
\begin{equation}
\label{eq:specgdr-strong-monotonicity}
\langle F(p)-F(q),p-q\rangle
\ge\frac12(p-q)^\top K_{\mathrm r}(p-q)
\ge\frac{\lambda_{\min}(K_{\mathrm r})}{2}
\|p-q\|_2^2.
\end{equation}
Thus $F$ is strongly monotone on $\Delta_n$.

\paragraph{Directional convergence.}
The Gram bounds ensure that $\mathcal V$ and $g$
are continuous on $\Delta_n$. Moreover,
\[
0<\lambda\sqrt{\frac dn}
\le\lambda\sqrt d\,\|p\|_2
\le\lambda\sqrt d,
\qquad \forall p\in\Delta_n.
\]
Together with~\eqref{eq:specgdr-strong-monotonicity},
these properties verify the assumptions of
Lemma~\ref{lem:dir_cv}. Hence there exists a unique
solution $p^\star$ to~\eqref{eq:specgdr-equilibrium},
and
\[
p_k\longrightarrow p^\star,
\qquad
\frac{W_k}{\tau_k}\longrightarrow
W_{\SpecGDr}^\star:=\mathcal V(p^\star).
\]
Since every row of $\mathcal V(p^\star)$ has unit norm,
we have $\|W_{\SpecGDr}^\star\|_F=\sqrt m$.
Consequently, $\frac{W_k}{\|W_k\|_F}
\longrightarrow
\frac{W_{\SpecGDr}^\star}{\sqrt m}.$
\end{proof}

\section{Generalization Guarantees}\label{app:generalization}

\subsection{Analysis of GD}

Define the Gram matrix
$G=(\langle H_i,H_j\rangle_F)_{i,j=1}^n$. We characterize the solution of the max-margin problem.

\begin{lemma}
\label{lem:gd-max-margin-characterization}
Assume that $G$ is positive definite and
$G^{-1}\mathbf1\geq0$. Then the max-margin problem
\begin{equation}
\label{eq:gd-max-margin}
\max_{\|W\|_F=1}\min_{i\in[n]}\langle W,H_i\rangle_F
\end{equation}
admits a unique solution $W_{\rm GD}^\star
=
\frac{\sum_{i=1}^n(G^{-1}\mathbf1)_iH_i}
{\sqrt{\mathbf1^\top G^{-1}\mathbf1}}.$
\end{lemma}

\begin{proof}
Set $a=G^{-1}\mathbf1$ and
$V=\sum_{i=1}^na_iH_i$. Then $\langle V,H_i\rangle_F=1$ and $\|V\|_F^2=\mathbf1^\top G^{-1}\mathbf1.$
Hence, for any $\|W\|_F=1$, 
\[
\min_{i\in[n]}\langle W,H_i\rangle_F
\leq
\frac{\langle W,V\rangle_F}{\mathbf1^\top a}
\leq
\frac{1}{\sqrt{\mathbf1^\top G^{-1}\mathbf1}}.
\]
Both inequalities are equalities for
$W=V/\|V\|_F$, and equality in the
Cauchy--Schwarz inequality ensures uniqueness.
\end{proof}

Let $r_{\mathrm{eff}}
=
\frac{\operatorname{tr}(A)\operatorname{tr}(B)}
{\|A\|\|B\|}$ be the effective dimension of the noise covariance.

\begin{lemma}
\label{lem:gd-approximation}
There exist universal constants $c,C>0$ such that,
for any $\delta\in(0,1/2)$, if $\frac{n\|S\|_F^2}{\lambda^2md}\le c$ and $r_{\mathrm{eff}}\ge Cn\log(2n/\delta),$
then, with probability at least $1-\delta$
\begin{align}
\left\|
W_{\rm GD}^\star
-
\frac{\sum_{i=1}^n H_i}
{\left\|\sum_{i=1}^n H_i\right\|_F}
\right\|_F
\le C\Bigg(
&\frac{n\|S\|_F^2}{\lambda^2md}
+\sqrt{\frac{n+\log(2/\delta)}{r_{\mathrm{eff}}}}
+\frac{n+\log(2/\delta)}{r_{\mathrm{eff}}}
\Bigg).
\label{eq:gd-approximation}
\end{align}
\end{lemma}

\begin{proof}
Recall that $H_i= \tilde y_iX_i=\xi_iS+E_i$, where $\xi_i=\widetilde y_i y_i$ , and the $E_i$ are
independent centered Gaussian matrices with covariance
$\lambda^2(B\otimes A)$ after vectorization.
\paragraph{Concentration of the Gram matrix.}
Applying Lemma~\ref{lem:gaussian-gram} with
$t=\log(8/\delta)$, and using
\[
\operatorname{tr}(A^2)\operatorname{tr}(B^2)
\le\frac{m^2d^2}{r_{\mathrm{eff}}},
\qquad
\|A\|_{\mathrm{op}}\|B\|_{\mathrm{op}}
=\frac{md}{r_{\mathrm{eff}}},
\]
we obtain, with probability at least $1-\delta/4$,
\[
\begin{aligned}
&\left\|
\frac{(\langle E_i,E_j\rangle_F)_{i,j=1}^n}
{\lambda^2md}-I_n
\right\|_{\mathrm{op}}\le C\left(
\sqrt{\frac{n+\log(8/\delta)}{r_{\mathrm{eff}}}}
+\frac{n+\log(8/\delta)}{r_{\mathrm{eff}}}
\right),
\end{aligned}
\]
and
\[
\sum_{i=1}^n\langle S,E_i\rangle_F^2
\le
C\lambda^2\|A\|_{\mathrm{op}}\|B\|_{\mathrm{op}}
\|S\|_F^2(n+\log(8/\delta)).
\]

Since $G_{ij}
=
\langle E_i,E_j\rangle_F
+\xi_i\xi_j\|S\|_F^2
+\xi_i\langle S,E_j\rangle_F
+\xi_j\langle S,E_i\rangle_F$ 
and $\|\xi\|_2=\sqrt n$, we obtain
\[
\begin{aligned}
&\left\|\frac{G}{\lambda^2md}-I_n\right\|_{\mathrm{op}}\le
\left\|
\frac{(\langle E_i,E_j\rangle_F)_{i,j=1}^n}
{\lambda^2md}-I_n
\right\|_{\mathrm{op}}
+\frac{n\|S\|_F^2}{\lambda^2md}+
\frac{2\sqrt n}{\lambda^2md}
\left(\sum_{i=1}^n\langle S,E_i\rangle_F^2\right)^{1/2}.
\end{aligned}
\]
Substituting the preceding concentration bounds and
absorbing the mixed term using $2\sqrt{ab}\le a+b$
yields
\begin{equation}
\begin{aligned}
\left\|\frac{G}{\lambda^2md}-I_n\right\|_{\mathrm{op}}
\le C\Bigg(
&\frac{n\|S\|_F^2}{\lambda^2md}
+\sqrt{\frac{n+\log(2/\delta)}{r_{\mathrm{eff}}}}+\frac{n+\log(2/\delta)}{r_{\mathrm{eff}}}
\Bigg),
\end{aligned}
\label{eq:gd-gram-concentration}
\end{equation}
where the constant has been adjusted.

Under the assumptions of the lemma, the constants
can be chosen so that
\begin{equation}
\left\|\frac{G}{\lambda^2md}-I_n\right\|_{\mathrm{op}}
\le\frac12.
\label{eq:gd-gram-small}
\end{equation}
Consequently,
\[
\frac{\lambda^2md}{2}I_n
\preceq G\preceq
\frac{3\lambda^2md}{2}I_n,
\]
and in particular $G\succ0$.

\paragraph{Positivity.}
\medskip
We now show that $G^{-1}\mathbf1>0$.
The case $n=1$ is immediate, so assume $n\ge2$.
For each $i\in[n]$, define $W_{-i}
=
\sum_{j\ne i}
\bigl(G_{-i,-i}^{-1}\mathbf1\bigr)_jH_j,$
where $G_{-i,-i}$ is the matrix obtained
by deleting the $i$-th row and column of $G$.
On the event \eqref{eq:gd-gram-small},
\[
\|W_{-i}\|_F^2
=\mathbf1^\top G_{-i,-i}^{-1}\mathbf1
\le\frac{2(n-1)}{\lambda^2md}.
\]
Consequently,
\[
|\langle S,W_{-i}\rangle_F|
\le\|S\|_F\|W_{-i}\|_F
\le\sqrt{\frac{2n\|S\|_F^2}{\lambda^2md}}
\le\sqrt{2c}.
\]

Conditionally on $(H_j)_{j\ne i}$ and the corruption signs,
$\langle E_i,W_{-i}\rangle_F$ is centered Gaussian with variance
\[
\begin{aligned}
\lambda^2\|A^{1/2}W_{-i}B^{1/2}\|_F^2
&\le\lambda^2\|A\|_{\mathrm{op}}
\|B\|_{\mathrm{op}}\|W_{-i}\|_F^2\le\frac{2n}{r_{\mathrm{eff}}},
\end{aligned}
\]
whenever
$\|W_{-i}\|_F^2\le 2(n-1)/(\lambda^2md)$.
Since this condition depends only on $(H_j)_{j\ne i}$,
the Gaussian tail bound gives
\[
\begin{aligned}
\mathbb P\Biggl(
&|\langle E_i,W_{-i}\rangle_F|
>2\sqrt{\frac{n\log(4n/\delta)}{r_{\mathrm{eff}}}},\|W_{-i}\|_F^2
\le\frac{2(n-1)}{\lambda^2md}
\Biggr)
\le\frac{\delta}{2n}.
\end{aligned}
\]
Taking a union bound over $i\in[n]$, we obtain,
with probability at least $1-\delta/2$,
\[
|\langle E_i,W_{-i}\rangle_F|
\le2\sqrt{\frac{n\log(4n/\delta)}{r_{\mathrm{eff}}}}
\]
simultaneously for every $i$ satisfying the preceding
bound on $\|W_{-i}\|_F$.

On the intersection with \eqref{eq:gd-gram-small},
all these norm bounds hold, and therefore
\[
\begin{aligned}
|\langle H_i,W_{-i}\rangle_F|
&\le|\langle S,W_{-i}\rangle_F|
+|\langle E_i,W_{-i}\rangle_F|\le\sqrt{2c}
+2\sqrt{\frac{n\log(4n/\delta)}{r_{\mathrm{eff}}}}
<1,
\end{aligned}
\]
where the last inequality follows by choosing $c$
sufficiently small and $C$ sufficiently large
in the assumptions of the lemma.

Finally, the Schur complement formula gives
\[
(G^{-1}\mathbf1)_i
=
\frac{
1-\langle H_i,W_{-i}\rangle_F
}{
G_{ii}-G_{i,-i}G_{-i,-i}^{-1}G_{-i,i}
}.
\]
The numerator is strictly positive by the preceding
estimate, while the denominator is the Schur complement of $G_{-i,-i}$, which is strictly positive 
since $G\succ0$. Hence $G^{-1}\mathbf1>0$.

\paragraph{Approximation of the max-margin direction.}
On the event \eqref{eq:gd-gram-small}, the Neumann series yields
\[
\left\|\lambda^2md\,G^{-1}\mathbf1-\mathbf1\right\|_2
\le
2\sqrt n
\left\|\frac{G}{\lambda^2md}-I_n\right\|_{\mathrm{op}}.
\]
Moreover, since for every $a\in\mathbb R^n$, $\|H(a)\|_F^2=a^\top Ga$, 
 the spectral bounds
\[
\frac{\lambda^2md}{2}I_n
\preceq G\preceq
\frac{3\lambda^2md}{2}I_n
\]
imply
\[
\begin{aligned}
&\frac{
\|H(\lambda^2md\,G^{-1}\mathbf1-\mathbf1)\|_F
}{
\|H(\mathbf1)\|_F
}\le
\sqrt{\frac{\lambda_{\max}(G)}{\lambda_{\min}(G)}}
\frac{
\|\lambda^2md\,G^{-1}\mathbf1-\mathbf1\|_2
}{\sqrt n}\le
2\sqrt3
\left\|\frac{G}{\lambda^2md}-I_n\right\|_{\mathrm{op}}.
\end{aligned}
\]

Finally, by Lemma~\ref{lem:gd-max-margin-characterization}, $W_{\rm GD}^\star
=
\frac{H(\lambda^2md\,G^{-1}\mathbf1)}
{\|H(\lambda^2md\,G^{-1}\mathbf1)\|_F}.$
Consequently,
\[
\begin{aligned}
&\left\|
W_{\rm GD}^\star
-\frac{\sum_{i=1}^nH_i}
{\left\|\sum_{i=1}^nH_i\right\|_F}
\right\|_F\le
2\frac{
\|H(\lambda^2md\,G^{-1}\mathbf1-\mathbf1)\|_F
}{
\|H(\mathbf1)\|_F
}\le
4\sqrt3
\left\|\frac{G}{\lambda^2md}-I_n\right\|_{\mathrm{op}},
\end{aligned}
\]
where the first inequality follows from the elementary bound
\[
\left\|
\frac{U}{\|U\|_F}-\frac{V}{\|V\|_F}
\right\|_F
\le\frac{2\|U-V\|_F}{\|V\|_F},
\]
valid for any nonzero matrices $U,V$.
Combining this with \eqref{eq:gd-gram-concentration}
proves \eqref{eq:gd-approximation}.
\end{proof}

\begin{corollary}[Generalization regimes of $\GD$]
\label{cor:gd-generalization}
Suppose that Assumption~\ref{ass:generalization-regime} holds, with $c_0$ sufficiently small
and $C_0$ sufficiently large, depending only on $K,r,\rho$.
Under the stepsize assumption of Proposition~\ref{prop:interpolation}, there exist 
constants $c,C>0$ such that, with probability at least
$1-\delta$, $\GD$ converges in direction to $W_{\GD}^\star$
and the following implications hold simultaneously for every
$\eta\in(0,1/2)$:
\begin{itemize}
    \item If $\Theta_{\GD}\le c\eta$, then
    \[
    \left|R(W_{\GD}^\star)-\frac12\right|\le\eta.
    \]
    \item If $\Theta_{\GD}\ge C\sqrt{\log(1/\eta)}$, then
    \[
    R(W_{\GD}^\star)\le\eta.
    \]
\end{itemize}
\end{corollary}

\begin{proof}
Recall that $T(W)=
\frac{\langle W,S\rangle_F}
{\lambda\|A^{1/2}WB^{1/2}\|_F}$. We establish the stronger comparison
\begin{equation}
c_*\Theta_{\GD}
\le T(W_{\GD}^\star)
\le C_*\Theta_{\GD}
\label{eq:gd-margin-comparison}
\end{equation}
with probability at least $1-\delta$, where $c_*,C_*>0$
are universal constants.

\paragraph{Dual weights.}
The signal-strength conditions in A2 imply
\[
\frac{n\|S\|_F^2}{\lambda^2md}\le\frac{c_0}{d},
\qquad
d\ge\frac{C_0}{c_0}h_\delta^2,
\qquad
r_{\mathrm{eff}}\ge\frac{md}{K^2}.
\]
In particular, $d\ge h_\delta\ge n$ and
$n\log(8n/\delta)\le h_\delta^2$.
Thus the conditions of Lemma~\ref{lem:gd-approximation}
are satisfied, and we obtain with probability at least 
$1-\delta/4$
\begin{equation}
\begin{aligned}
e_G:=\left\|\frac{G}{\lambda^2md}-I_n\right\|_{\mathrm{op}}\le C_K\left(
\frac{c_0}{d}
+\sqrt{\frac{h_\delta}{md}}
+\frac{h_\delta}{md}
\right)
\le\frac{\mu^2}{256},
\end{aligned}
\label{eq:gd-generalization-gram}
\end{equation}
provided $c_0$ is sufficiently small and $C_0$
sufficiently large.

On this event, $G^{-1}\mathbf1>0$ and $0\preceq G$. Let $p^\star$ be the unique minimizer of the quadratic form $p^\top Gp$ over $\Delta_n$. One can check that $p^\star
=\frac{G^{-1}\mathbf1}{\mathbf1^\top G^{-1}\mathbf1}$. Set $u^\star=\frac{p^\star}{\|p^\star\|_2}$ and $\bar p=\frac{\mathbf1}{n}.$

We now show that $p^\star$ is close to $\bar p$.
Since $Gp^\star$ is proportional to $\mathbf1$ and
$p^\star,\bar p\in\Delta_n$, we have
$(p^\star-\bar p)^\top Gp^\star=0$.
It follows that
\[
\begin{aligned}
\|p^\star-\bar p\|_2^2
&=(p^\star-\bar p)^\top p^\star
=(p^\star-\bar p)^\top\left(I_n-\frac{G}{\lambda^2md}\right)p^\star\\
&\le e_G\|p^\star-\bar p\|_2\|p^\star\|_2\\
&\le e_G\|p^\star-\bar p\|_2\left(\frac1{\sqrt n}+\|p^\star-\bar p\|_2\right),
\end{aligned}
\]
where we used $\|\bar p\|_2=1/\sqrt n$.
Consequently,
\begin{equation}
\sqrt n\|p^\star-\bar p\|_2
\le\frac{e_G}{1-e_G}
\le\frac{\mu}{8},
\label{eq:gd-dual-weights}
\end{equation}
where the last inequality follows from
$e_G\le\mu^2/256$ and $0<\mu\le1$.

By Hoeffding's inequality and the sample-size condition
in A2, with probability at least $1-\delta/4$,
\[
\left|\frac1n\sum_{i=1}^n\xi_i-\mu\right|
\le\frac{\mu}{8}.
\]
Together with
$|\xi^\top(p^\star-\bar p)|
\le\sqrt n\|p^\star-\bar p\|_2$,
this implies
\begin{equation}
\frac{\mu}{2}\sqrt n
\le a^\star:=\xi^\top u^\star
\le2\mu\sqrt n.
\label{eq:gd-weighted-labels}
\end{equation}
By Lemma~\ref{lem:gd-max-margin-characterization},
$W_{\GD}^\star$ is a positive multiple of $H(u^\star)$.
Since $T$ is invariant under positive rescaling,
we may evaluate the test margin at $H(u^\star)$.

\paragraph{Signal score.}
Applying \eqref{eq:gaussian-linear-concentration}
of Lemma~\ref{lem:gaussian-gram} with
$t=\log(8/\delta)$ gives, with probability at least
$1-\delta/4$,
\[
\sup_{\|u\|_2=1}
|\langle S,A^{1/2}Z(u)B^{1/2}\rangle_F|\le
C\|A^{1/2}SB^{1/2}\|_F
\sqrt{n+\log(8/\delta)}
\le C_K\|S\|_F\sqrt{h_\delta},
\]
where the last inequality follows from Assumption~\ref{ass:generalization-regime}.
Since this bound holds uniformly over $u$, it also
applies to the data-dependent vector $u^\star$.

Using the decomposition $\langle H(u^\star),S\rangle_F
=a^\star\|S\|_F^2
+\lambda\langle S,A^{1/2}Z(u^\star)B^{1/2}\rangle_F,$
we obtain
\[
\frac{
\lambda|\langle S,A^{1/2}Z(u^\star)B^{1/2}\rangle_F|
}{
\mu\sqrt n\|S\|_F^2
}\le
\frac{C_K}{\mu}
\sqrt{\frac{\lambda^2h_\delta}{n\|S\|_F^2}}
\le\frac{C_K}{\mu\sqrt{C_0}}
\le\frac14,
\]
where the second inequality follows from
$\|S\|_F^2/\lambda^2\ge C_0d/n$ and
$h_\delta\le d$, both consequences of Assumption~\ref{ass:generalization-regime}.
The last inequality holds for sufficiently large $C_0$.
Combining this estimate with
\eqref{eq:gd-weighted-labels} yields
\begin{equation}
\frac{\mu}{4}\sqrt n\|S\|_F^2
\le\langle H(u^\star),S\rangle_F
\le3\mu\sqrt n\|S\|_F^2.
\label{eq:gd-signal-score}
\end{equation}

\paragraph{Test-noise norm.}
Applying Lemma~\ref{lem:gaussian-gram} with $A^2$
and $B^2$ in place of $A$ and $B$, and failure
probability $\delta/4$, gives
\[
\sup_{\|u\|_2=1}
\left|\frac{\|AZ(u)B\|_F^2}{\operatorname{tr}(A^2)\operatorname{tr}(B^2)}-1\right|
\le C_K\left(
\sqrt{\frac{h_\delta}{md}}
+\frac{h_\delta}{md}
\right)
\le\frac14.
\]
Here we used the spectral bounds in Assumption~\ref{ass:generalization-regime} and $\operatorname{tr}(A^2)\operatorname{tr}(B^2) \ge md$,
which follows from the trace normalizations.

Moreover, $|a^\star|\le\sqrt n$ and the upper
signal-strength bound in Assumption~\ref{ass:generalization-regime} imply
\[
\frac{
|a^\star|\|A^{1/2}SB^{1/2}\|_F
}{
\lambda\sqrt{\operatorname{tr}(A^2)\operatorname{tr}(B^2)} 
}
\le
K\sqrt{\frac{n\|S\|_F^2}{\lambda^2md}}
\le K\sqrt{\frac{c_0}{d}}
\le\frac14.
\]
Using the decomposition $A^{1/2}H(u^\star)B^{1/2}
=
a^\star A^{1/2}SB^{1/2}
+\lambda AZ(u^\star)B,$
we obtain by the triangle inequality
\begin{equation}
\frac{\lambda}{2}\sqrt{\operatorname{tr}(A^2)\operatorname{tr}(B^2)}
\le
\|A^{1/2}H(u^\star)B^{1/2}\|_F
\le
2\lambda\sqrt{\operatorname{tr}(A^2)\operatorname{tr}(B^2)}.
\label{eq:gd-test-noise}
\end{equation}

\paragraph{Margin comparison and risk bounds.}
Combining \eqref{eq:gd-signal-score} and
\eqref{eq:gd-test-noise} yields
\begin{equation}
\frac{\mu\sqrt n\|S\|_F^2}{8\lambda^2\sqrt{\operatorname{tr}(A^2)\operatorname{tr}(B^2)}}
\le T(W_{\GD}^\star)
\le
\frac{6\mu\sqrt n\|S\|_F^2}{\lambda^2\sqrt{\operatorname{tr}(A^2)\operatorname{tr}(B^2)}}.
\label{eq:gd-margin-bounds}
\end{equation}
Furthermore, Assumption~\ref{ass:generalization-regime} implies
\[
0\le
\frac{
\mu^2n\|A^{1/2}SB^{1/2}\|_F^2
}{
\lambda^2\operatorname{tr}(A^2)\operatorname{tr}(B^2)
}
\le
\frac{K^2n\|S\|_F^2}{\lambda^2md}
\le\frac{K^2c_0}{d}\le1.
\]
It follows from the definition of $\Theta_{\GD}$
in \eqref{eq:snr-gd-main} that
\[
\Theta_{\GD}
\le
\frac{\mu\sqrt n\|S\|_F^2}{\lambda^2\sqrt{\operatorname{tr}(A^2)\operatorname{tr}(B^2)}}
\le
\sqrt2\,\Theta_{\GD}.
\]
Together with \eqref{eq:gd-margin-bounds}, this proves
\eqref{eq:gd-margin-comparison}.
The Gram, label, signal-score, and test-noise events
have total failure probability at most $\delta$.
On their intersection, $T(W_{\GD}^\star)>0$.
Since $R(W)=\Phi(-T(W))$ and
$|\Phi(-x)-1/2|\le |x|/\sqrt{2\pi}$, we have
\[
\Theta_{\GD}
\le\frac{\sqrt{2\pi}}{C_*}\eta
\quad\Longrightarrow\quad
\left|R(W_{\GD}^\star)-\frac12\right|
\le\eta.
\]
Similarly, using $\Phi(-x)\le e^{-x^2/2}$ for $x\ge0$,
\[
\Theta_{\GD}
\ge\frac{\sqrt2}{c_*}\sqrt{\log(1/\eta)}
\quad\Longrightarrow\quad
R(W_{\GD}^\star)\le\eta.
\]

Finally, directional convergence, the continuity of $R$ around $W_{\GD}^\star\neq 0$
and positive scale invariance of $R$ yield $R(W_k)\longrightarrow R(W_{\GD}^\star).$

\end{proof}

\subsection{Analysis of $\GDr$}
\label{app:analysis_gdr}

We first characterize the direction selected by row-normalized
GD. 
Recall that the limiting direction of GDr solves
the row-constrained max-margin problem
\begin{equation}
\label{eq:gdr-max-margin}
\gamma_{\GDr}^\star
=
\max_{\|W\|_{2,\infty}\le1}
\min_{i\in[n]}\langle W,H_i\rangle_F,
\end{equation}
To characterize its solution, observe that
\[
\min_{i\in[n]}\langle W,H_i\rangle_F
=
\min_{p\in\Delta_n}\langle W,H(p)\rangle_F.
\]
Since the objective is bilinear and both feasible
sets are convex and compact, Sion's minimax theorem gives
\[
\begin{aligned}
\gamma_{\GDr}^\star
&=\min_{p\in\Delta_n}
\max_{\|W\|_{2,\infty}\le1}
\langle W,H(p)\rangle_F=\min_{p\in\Delta_n}
\sum_{j=1}^m\|H(p)_{j,:}\|_2,
\end{aligned}
\]
where the second equality follows from the duality
between the row-$\ell_{2,\infty}$ and row-$\ell_{2,1}$
norms.

Writing
$(G_j)_{ik}
=\langle(H_i)_{j,:},(H_k)_{j,:}\rangle$,
we have $\|H(p)_{j,:}\|_2^2=p^\top G_jp$.

\begin{lemma}
\label{lem:norgd-solution}
Suppose that $G_j\succ0$ for every $j\in[m]$.
Then the dual objective
\[
F(p)
=
\sum_{j=1}^m\sqrt{p^\top G_jp},
\qquad p\in\Delta_n,
\]
has a unique minimizer $p^\star$.
Moreover, the max-margin problem
\eqref{eq:gdr-max-margin} has the unique solution
\[
(W_{\GDr}^\star)_{j,:}
=
\frac{H(p^\star)_{j,:}}
{\sqrt{(p^\star)^\top G_jp^\star}},
\qquad j\in[m],
\]
with optimal margin
$\gamma_{\GDr}^\star=F(p^\star)>0$.
\end{lemma}

\begin{proof} We first prove the uniqueness of the dual minimizer, then construct a max-margin solution and show it is unique.
\paragraph{Uniqueness of the dual minimizer.}
Since $G_j\succ0$, each function
$p\mapsto\sqrt{p^\top G_jp}=\|G_j^{1/2}p\|_2$
is strictly convex on $\Delta_n$.
Thus $F$ is strictly convex on $\Delta_n$,
and compactness ensures the existence of a
unique minimizer $p^\star$.

\paragraph{Construction of the max-margin solution.}
Since $p^\top G_jp>0$ for every $p\in\Delta_n$,
the function $F$ is differentiable, with
\[
\begin{aligned}
\frac{\partial F}{\partial p_i}(p)
&=\sum_{j=1}^m
\frac{(G_jp)_i}{\sqrt{p^\top G_jp}}=\sum_{j=1}^m
\frac{\langle H(p)_{j,:},(H_i)_{j,:}\rangle}
{\|H(p)_{j,:}\|_2}.
\end{aligned}
\]

Define $W_{\GDr}^\star$ as in the lemma statement.
By construction,
$\|W_{\GDr}^\star\|_{2,\infty}=1$, and
\begin{equation}
\label{eq:norgd-margin-gradient}
\langle W_{\GDr}^\star,H_i\rangle_F
=
\frac{\partial F}{\partial p_i}(p^\star).
\end{equation}

Since $p^\star$ minimizes $F$ over $\Delta_n$,
first-order optimality gives for all $p\in\Delta_n$
\[
\langle\nabla F(p^\star),p-p^\star\rangle
\ge0.
\]
Taking $p=e_i$ and using the positive
homogeneity of $F$, we obtain
\[
\frac{\partial F}{\partial p_i}(p^\star)
\ge
\langle\nabla F(p^\star),p^\star\rangle
=F(p^\star).
\]

By \eqref{eq:norgd-margin-gradient},
\[
\min_i\langle W_{\GDr}^\star,H_i\rangle_F
\ge F(p^\star)=\gamma_{\GDr}^\star.
\]
Since $W_{\GDr}^\star$ is feasible, equality
must hold, proving its optimality.

\paragraph{Uniqueness of the max-margin solution.}
Let $W$ be any other maximizer. Then
\[
\begin{aligned}
F(p^\star)
&\le\langle W,H(p^\star)\rangle_F\le\sum_{j=1}^m
\|W_{j,:}\|_2\|H(p^\star)_{j,:}\|_2\le F(p^\star).
\end{aligned}
\]
All inequalities must therefore be equalities.
Since $H(p^\star)_{j,:}\ne0$ for every $j$,
equality in the row-wise Cauchy--Schwarz
inequalities forces
\[
W_{j,:}
=
\frac{H(p^\star)_{j,:}}
{\|H(p^\star)_{j,:}\|_2}
=
(W_{\GDr}^\star)_{j,:}.
\]
Hence $W=W_{\GDr}^\star$, proving uniqueness.
\end{proof}

\begin{corollary}[Generalization regimes of $\GDr$]
\label{cor:norgd-generalization}
Suppose that Assumption~\ref{ass:generalization-regime} holds,
with $c_0$ sufficiently small and $C_0$ sufficiently large,
depending only on $K,r,\rho$.
Under the initialization and stepsize conditions of Proposition~1,
there exist universal constants $c,C>0$ such that, with
probability at least $1-\delta$, $\GDr$ converges in direction
to $W_{\GDr}^\star$ and the following implications hold
simultaneously for every $\eta\in(0,1/2)$:
\begin{itemize}
\item If $\Theta_{\GDr}\le c\eta$, then
\[
\left|R(W_{\GDr}^\star)-\frac12\right|\le\eta.
\]
\item If $\Theta_{\GDr}\ge C\sqrt{\log(1/\eta)}$, then
\[
R(W_{\GDr}^\star)\le\eta.
\]
\end{itemize}
\end{corollary}

\begin{proof}
As for GD, we prove
\begin{equation}
c_*\Theta_{\GDr}\le T(W_{\GDr}^\star)
\le C_*\Theta_{\GDr},
\label{eq:norgd-margin-comparison}
\end{equation}
with probability at least $1-\delta$, for universal
constants $c_*,C_*>0$.

\medskip
\noindent\textit{Row Gram matrices concentration.}
For each $j\in[m]$, apply Lemma~\ref{lem:gaussian-gram} with
$A$ replaced by $a_je_je_j^\top$, $S$ replaced by
$e_je_j^\top S$, and $t=\log(8m/\delta)$, where $e_j$ is
the $j$th standard basis vector of $\mathbb R^m$.
Expanding the row Gram as in the GD proof and taking a
union bound over the rows gives, with probability at least
$1-\delta/4$,
\[
\left\|\frac{G_j}{\lambda^2a_jd}-I_n\right\|_{\mathrm{op}}
\le C_K\left(
\sqrt{\frac{h_\delta}{d}}+\frac{h_\delta}{d}
+\frac{n\|S_{j,:}\|_2^2}{\lambda^2a_jd}
\right),
\qquad j\in[m].
\]
Here the signal--noise cross term is bounded by $C_K\sqrt{
\frac{n\|S_{j,:}\|_2^2}{\lambda^2a_jd}
\frac{h_\delta}{d}},$
and absorbed using $2\sqrt{ab}\le a+b$.
The row-energy condition and $a_j\ge K^{-1}$ imply
\[
\max_j\frac{n\|S_{j,:}\|_2^2}{\lambda^2a_jd}
\le\frac{Kn\|S\|_F^2}{\lambda^2m}.
\]
Moreover, the signal-strength window implies
$d\ge(C_0/c_0)h_\delta^2$ and
$n\|S\|_F^2/(\lambda^2m)\le c_0$.
Consequently,
\begin{equation}
\begin{aligned}
e_{\mathrm r}
&:=\max_j
\left\|\frac{G_j}{\lambda^2a_jd}-I_n\right\|_{\mathrm{op}}\le C_K\left(
\sqrt{\frac{h_\delta}{d}}
+\frac{n\|S\|_F^2}{\lambda^2m}\right)
\le\min\left\{\frac1{16},\frac{\mu^2}{256}\right\},
\end{aligned}
\label{eq:norgd-row-gram-control}
\end{equation}
after choosing $c_0,C_0$ appropriately.
In particular, every $G_j$ is positive definite, and
Lemma~\ref{lem:norgd-solution} applies.

\medskip
\noindent\textit{Dual weights.}
Set $u^\star=p^\star/\|p^\star\|_2$ and $\bar p=\mathbf1/n$.
First-order optimality gives
\[
0\ge(p^\star-\bar p)^\top\nabla F(p^\star)
=\sum_{j=1}^m
\frac{(p^\star-\bar p)^\top G_jp^\star}
{\sqrt{(p^\star)^\top G_jp^\star}}.
\]
Since $(p^\star-\bar p)^\top\bar p=0$,
\eqref{eq:norgd-row-gram-control} implies, for every $j$,
\[
(p^\star-\bar p)^\top G_jp^\star
\ge\lambda^2a_jd\Bigl(
\|p^\star-\bar p\|_2^2
-e_{\mathrm r}\|p^\star-\bar p\|_2\|p^\star\|_2
\Bigr).
\]
All denominators in the preceding sum are positive. Thus
\[
\|p^\star-\bar p\|_2^2
\le e_{\mathrm r}\|p^\star-\bar p\|_2\|p^\star\|_2.
\]
Using $\|p^\star\|_2\le n^{-1/2}+\|p^\star-\bar p\|_2$
and treating $p^\star=\bar p$ separately, we obtain
\begin{equation}
\sqrt n\|p^\star-\bar p\|_2
\le\frac{e_{\mathrm r}}{1-e_{\mathrm r}}
\le\frac\mu8.
\label{eq:norgd-dual-weights}
\end{equation}
Hoeffding's inequality and the sample-size condition give,
with probability at least $1-\delta/4$,
\[
\left|\frac1n\sum_{i=1}^n\xi_i-\mu\right|\le\frac\mu8.
\]
On the intersection of these events,
\[
\frac{3\mu}{4}\le\xi^\top p^\star\le\frac{5\mu}{4},
\qquad
\frac1{\sqrt n}\le\|p^\star\|_2
\le\frac{1+\mu/8}{\sqrt n}.
\]
Consequently,
\begin{equation}
\frac\mu2\sqrt n
\le a^\star:=\xi^\top u^\star\le2\mu\sqrt n.
\label{eq:norgd-weighted-labels}
\end{equation}

\medskip
\noindent\textit{Row normalization.}
By Lemma~\ref{lem:norgd-solution} and positive scale invariance
of row normalization,
$W_{\GDr}^\star=\mathcal R(H(u^\star))$.
Define the diagonal matrix $D\in\mathbb R^{m\times m}$ by
\[
D_{jj}=\frac{\lambda\sqrt{a_jd}}{\|H(u^\star)_{j,:}\|_2}.
\]
Since $\|H(u^\star)_{j,:}\|_2^2=(u^\star)^\top G_ju^\star$,
\eqref{eq:norgd-row-gram-control} gives
\begin{equation}
(1+e_{\mathrm r})^{-1/2}I_m\preceq D
\preceq(1-e_{\mathrm r})^{-1/2}I_m,
\qquad
\|D-I_m\|_{\mathrm{op}}\le2e_{\mathrm r}.
\label{eq:norgd-row-factors}
\end{equation}
The exact representation is therefore
\begin{equation}
W_{\GDr}^\star
=\frac1{\lambda\sqrt d}A^{-1/2}D H(u^\star).
\label{eq:norgd-factorization}
\end{equation}
Here $A$ is diagonal, as assumed in the model, so $A$ and $D$
commute.

\medskip
\noindent\textit{Signal score.}
Apply \eqref{eq:gaussian-linear-concentration} of
Lemma~\ref{lem:gaussian-gram} with $A=I_m$, and apply
Lemma~\ref{lem:gaussian-column}, both with $t=\log(16/\delta)$.
With probability at least $1-\delta/4$, simultaneously
for all $\|u\|_2=1$,
\[
|\langle S,Z(u)B^{1/2}\rangle_F|
\le C_K\|S\|_F\sqrt{h_\delta},
\qquad
\|Z(u)\|_{\mathrm{op}}\le C\sqrt m.
\]
For the second bound, we used $m\ge d\ge h_\delta\ge n$.
Since $\operatorname{rank}(S)\le r$, operator--nuclear norm
duality and \eqref{eq:norgd-row-factors} imply
\[
\begin{aligned}
|\langle S,(D-I_m)Z(u^\star)B^{1/2}\rangle_F|
&\le\|S\|_*\|D-I_m\|_{\mathrm{op}}
\|Z(u^\star)\|_{\mathrm{op}}\|B^{1/2}\|_{\mathrm{op}}\\
&\le C_{K,r}e_{\mathrm r}\|S\|_F\sqrt m,
\end{aligned}
\]
where $\|S\|_*\le\sqrt r\|S\|_F$.
Thus
\[
|\langle S,DZ(u^\star)B^{1/2}\rangle_F|
\le C_{K,r}\|S\|_F
\bigl(\sqrt{h_\delta}+e_{\mathrm r}\sqrt m\bigr).
\]
The expression \eqref{eq:norgd-factorization} gives
\[
\langle W_{\GDr}^\star,S\rangle_F
=\frac{a^\star}{\lambda\sqrt d}
\langle S,A^{-1/2}DS\rangle_F
+\frac1{\sqrt d}\langle S,DZ(u^\star)B^{1/2}\rangle_F.
\]
Moreover,
\[
(1+e_{\mathrm r})^{-1/2}\|A^{-1/4}S\|_F^2
\le\langle S,A^{-1/2}DS\rangle_F
\le(1-e_{\mathrm r})^{-1/2}\|A^{-1/4}S\|_F^2.
\]
Using $\|A^{-1/4}S\|_F^2\ge K^{-1/2}\|S\|_F^2$ and
\eqref{eq:norgd-row-gram-control}, the relative size of the
noise contribution satisfies
\[
\begin{aligned}
\frac{\lambda|\langle S,DZ(u^\star)B^{1/2}\rangle_F|}
{\mu\sqrt n\|A^{-1/4}S\|_F^2}&\le\frac{C_{K,r}}\mu
\left(
\frac{\lambda^2h_\delta}{n\|S\|_F^2}
+\frac{\lambda^2m e_{\mathrm r}^2}{n\|S\|_F^2}
\right)^{1/2}\\
&\le\frac{C_{K,r}}\mu
\left(
\frac{\lambda^2h_\delta}{n\|S\|_F^2}
+\frac{\lambda^2m h_\delta}{nd\|S\|_F^2}
+\frac{n\|S\|_F^2}{\lambda^2m}
\right)^{1/2}\\
&\le\frac{C_{K,r}}\mu\sqrt{C_0^{-1}+c_0}
\le\frac18.
\end{aligned}
\]
The penultimate inequality uses the lower bounds provided by Assumption~\ref{ass:generalization-regime}
\[
\frac{\|S\|_F^2}{\lambda^2}\ge\frac{C_0d}{n},
\qquad
\frac{\|S\|_F^2}{\lambda^2}\ge\frac{C_0mh_\delta^2}{nd},
\]
together with $h_\delta\le d$, $h_\delta\ge1$, and the
upper signal-strength bound. The last inequality follows by
choosing $c_0,C_0$ appropriately.
Combining these estimates with \eqref{eq:norgd-weighted-labels}
yields
\begin{equation}
\frac{\mu\sqrt n}{4\lambda\sqrt d}\|A^{-1/4}S\|_F^2
\le\langle W_{\GDr}^\star,S\rangle_F
\le\frac{3\mu\sqrt n}{\lambda\sqrt d}\|A^{-1/4}S\|_F^2.
\label{eq:norgd-signal-score}
\end{equation}

\medskip
\noindent\textit{Test-noise norm.}
Applying Lemma~\ref{lem:gaussian-gram} with $B^2$ in place of
$B$ and $t=\log(8/\delta)$ gives, with probability at least
$1-\delta/4$,
\[
\sup_{\|u\|_2=1}
\left|\frac{\|A^{1/2}Z(u)B\|_F^2}
{m\operatorname{tr}(B^2)}-1\right|
\le C_K\left(\sqrt{\frac{h_\delta}{md}}
+\frac{h_\delta}{md}\right)\le\frac14.
\]
We used $\operatorname{tr}(A)=m$,
$\operatorname{tr}(B^2)\ge d$, and the spectral bounds in
Assumption~\ref{ass:generalization-regime}.
Moreover,
\[
\frac{|a^\star|\|SB^{1/2}\|_F}
{\lambda\sqrt{m\operatorname{tr}(B^2)}}
\le\sqrt{\frac{Kn\|S\|_F^2}{\lambda^2md}}
\le\sqrt{\frac{Kc_0}{d}}\le\frac18.
\]
Multiplying \eqref{eq:norgd-factorization} by the covariance
square roots gives
\[
A^{1/2}W_{\GDr}^\star B^{1/2}
=\frac1{\lambda\sqrt d}D
\left(a^\star SB^{1/2}
+\lambda A^{1/2}Z(u^\star)B\right).
\]
The preceding estimates, \eqref{eq:norgd-row-factors}, and
the triangle and reverse triangle inequalities imply
\begin{equation}
\frac12\sqrt{\frac{m\operatorname{tr}(B^2)}d}
\le\|A^{1/2}W_{\GDr}^\star B^{1/2}\|_F
\le2\sqrt{\frac{m\operatorname{tr}(B^2)}d}.
\label{eq:norgd-test-noise}
\end{equation}

\medskip
\noindent\textit{Margin comparison and risk bounds.}
Combining \eqref{eq:norgd-signal-score} and
\eqref{eq:norgd-test-noise} yields
\[
\frac{\mu\sqrt n\|A^{-1/4}S\|_F^2}
{8\lambda^2\sqrt{m\operatorname{tr}(B^2)}}
\le T(W_{\GDr}^\star)
\le\frac{6\mu\sqrt n\|A^{-1/4}S\|_F^2}
{\lambda^2\sqrt{m\operatorname{tr}(B^2)}}.
\]
Furthermore,
\[
0\le\frac{\mu^2n\|SB^{1/2}\|_F^2}
{\lambda^2m\operatorname{tr}(B^2)}
\le\frac{Kn\|S\|_F^2}{\lambda^2md}
\le\frac{Kc_0}{d}\le1.
\]
The definition of $\Theta_{\GDr}$ in
\eqref{eq:snr-gdr-main} therefore gives
\[
\Theta_{\GDr}
\le\frac{\mu\sqrt n\|A^{-1/4}S\|_F^2}
{\lambda^2\sqrt{m\operatorname{tr}(B^2)}}
\le\sqrt2\,\Theta_{\GDr}.
\]
This proves \eqref{eq:norgd-margin-comparison}, for example
with $c_*=1/8$ and $C_*=6\sqrt2$.
The row-Gram, label, signal-score, and test-noise events have
total failure probability at most $\delta$.

On their intersection, $T(W_{\GDr}^\star)>0$.
Since $R(W)=\Phi(-T(W))$,
$|\Phi(-x)-1/2|\le|x|/\sqrt{2\pi}$, and
$\Phi(-x)\le e^{-x^2/2}$ for $x\ge0$, we obtain
\[
\Theta_{\GDr}\le\frac{\sqrt{2\pi}}{C_*}\eta
\quad\Longrightarrow\quad
\left|R(W_{\GDr}^\star)-\frac12\right|\le\eta,
\]
and
\[
\Theta_{\GDr}\ge\frac{\sqrt2}{c_*}\sqrt{\log(1/\eta)}
\quad\Longrightarrow\quad R(W_{\GDr}^\star)\le\eta.
\]

Finally, Lemma~\ref{lem:norgd-solution} gives a unique
max-margin solution with strictly positive training margins.
Therefore
$W_k/\tau_k\to W_{\GDr}^\star$.
Since $A,B\succ0$, the risk is continuous away from zero,
and positive scale invariance yields
\[
R(W_k)=R(W_k/\tau_k)\longrightarrow R(W_{\GDr}^\star).
\]
\end{proof}

\subsection{Analysis of $\SpecGD$}
\label{app:analysis_specgd}

We first characterize the spectral max-margin solution and control
its dual weights. We then estimate its signal score and test-noise
norm directly, as in the analyses of $\GD$ and $\GDr$.
The directional-convergence argument is the exponential-loss
specialization of normalized steepest descent
\citep[Theorem~3 and Appendix~F.1]{fan2025implicitbiasspectraldescent}.
Recall that $Y(u)=\lambda^{-1}H(u)B^{-1/2}$ for
$u\in\mathbb R^n$, and define
\[
\varepsilon
=\sup_{\|u\|_2=1}
\left\|\frac{Y(u)^\top Y(u)}m-I_d\right\|_{\mathrm{op}}.
\]

\begin{lemma}
\label{lem:specgd-direction}
Suppose that $m\ge d$, $B\succ0$, and $\varepsilon\le1/4$.
Then $p^\star=\operatorname*{arg\,min}_{p\in\Delta_n}\|H(p)\|_*$
is uniquely defined, and the max-margin problem $\max_{\|W\|_{\mathrm{op}}\le1}
\min_{i\in[n]}\langle W,H_i\rangle_F$
has the unique solution 
\[
W_{\SpecGD}^\star=\mathcal P(H(p^\star)).
\]
Furthermore, the optimal solution $p^\star$ satisfies  $\|H(p^\star)\|_*>0$, and
\begin{equation}
\sqrt n\left\|p^\star-\frac{\mathbf1}{n}\right\|_2
\le\frac{\varepsilon}{1-\varepsilon}.
\label{eq:specgd-dual-close}
\end{equation}
Moreover, under Assumption~\ref{ass:stepsize}  we have $\frac{W_k}{\|W_k\|_{\mathrm{op}}}
\longrightarrow W_{\SpecGD}^\star.$
\end{lemma}

\begin{proof}
By homogeneity, the definition of $\varepsilon$ gives
\begin{equation}
(1-\varepsilon)m\|u\|_2^2I_d
\preceq Y(u)^\top Y(u)
\preceq(1+\varepsilon)m\|u\|_2^2I_d,
\qquad u\in\mathbb R^n.
\label{eq:specgd-isometry}
\end{equation}
Thus $H(u)$ has full column rank whenever $u\ne0$.

\medskip
\noindent\textit{Max-margin characterization.}
The function $F(p)=\|H(p)\|_*$ attains its minimum on
$\Delta_n$ and is differentiable there, with $\frac{\partial F}{\partial p_i}(p)
=\langle\mathcal P(H(p)),H_i\rangle_F.$
Let $p^\star$ be a minimizer and set
$W_{\SpecGD}^\star=\mathcal P(H(p^\star))$.
First-order optimality and positive homogeneity give
\[
\langle W_{\SpecGD}^\star,H_i\rangle_F
=\frac{\partial F}{\partial p_i}(p^\star)
\ge\langle\nabla F(p^\star),p^\star\rangle
=F(p^\star)>0.
\]
Conversely, every $W$ with $\|W\|_{\mathrm{op}}\le1$ satisfies
\[
\min_i\langle W,H_i\rangle_F
\le\langle W,H(p^\star)\rangle_F
\le\|H(p^\star)\|_*.
\]
Hence $W_{\SpecGD}^\star$ is a max-margin solution with
optimal margin $F(p^\star)$.

For any other max-margin solution, equality must hold in the
last display. Write $H(p^\star)=U\Sigma V^\top$, where
$U\in\mathbb R^{m\times d}$ has orthonormal columns,
$V\in\mathbb R^{d\times d}$ is orthogonal, and every diagonal
entry of $\Sigma$ is positive.
Equality in operator--nuclear norm duality forces
$u_j^\top Wv_j=1$ for every $j\in[d]$.
Since $\|W\|_{\mathrm{op}}\le1$, this implies $Wv_j=u_j$,
and hence $W=UV^\top=W_{\SpecGD}^\star$.

The dual minimizer is also unique. Indeed, if $p,q\in\Delta_n$
are distinct minimizers, the preceding argument shows that
$H(p)$ and $H(q)$ have the same polar factor
$W_{\SpecGD}^\star$. Write
\[
H(p)=W_{\SpecGD}^\star R_p,
\qquad
H(q)=W_{\SpecGD}^\star R_q,
\qquad R_p,R_q\succ0.
\]
Choosing $t>0$ to be an eigenvalue of
$R_p^{-1/2}R_qR_p^{-1/2}$ makes $R_q-tR_p$ singular.
Thus $H(q-tp)$ is rank deficient, although $q-tp\ne0$
because $p,q$ are distinct probability vectors.
This contradicts \eqref{eq:specgd-isometry}.

\medskip
\noindent\textit{Dual weights.}
Polarizing \eqref{eq:specgd-isometry} for unit vectors and
then using homogeneity yields
\begin{equation}
\left\|
\frac{Y(u)^\top Y(v)+Y(v)^\top Y(u)}{2m}
-\langle u,v\rangle I_d
\right\|_{\mathrm{op}}
\le\varepsilon\|u\|_2\|v\|_2.
\label{eq:specgd-polarization}
\end{equation}
For $p\in\Delta_n$ and $v\in\mathbb R^n$, the gradient formula
and the expression for the polar factor give
\[
\langle\nabla F(p),v\rangle
=\lambda^2\operatorname{tr}\left(
Y(v)^\top Y(p)B^{1/2}
(H(p)^\top H(p))^{-1/2}B^{1/2}\right).
\]
The matrix multiplying $Y(v)^\top Y(p)$ in this trace is
symmetric positive definite. Only the symmetric part of
$Y(v)^\top Y(p)$ contributes, so
\eqref{eq:specgd-polarization} implies
\[
\begin{aligned}
\langle\nabla F(p),v\rangle
\ge{}&\lambda^2m\bigl(
\langle p,v\rangle-\varepsilon\|p\|_2\|v\|_2\bigr)\operatorname{tr}\left(
B(H(p)^\top H(p))^{-1/2}\right).
\end{aligned}
\]
Set $\bar p=\mathbf1/n$.
First-order optimality gives
$\langle\nabla F(p^\star),p^\star-\bar p\rangle\le0$,
while $(p^\star-\bar p)^\top p^\star
=\|p^\star-\bar p\|_2^2$.
Since the trace above is positive, we obtain
\[
\begin{aligned}
\|p^\star-\bar p\|_2^2
&\le\varepsilon\|p^\star-\bar p\|_2\|p^\star\|_2\le\varepsilon\|p^\star-\bar p\|_2
\left(\frac1{\sqrt n}+\|p^\star-\bar p\|_2\right).
\end{aligned}
\]
Rearranging proves \eqref{eq:specgd-dual-close}.

\medskip
\noindent\textit{Directional convergence.}
We recall the normalized steepest-descent argument
\citep[Theorem~3 and Appendix~F.1]{fan2025implicitbiasspectraldescent}
in our exponential-loss setting.
Writing $p_k$ for the normalized exponential-loss weights,
operator--nuclear norm duality gives
\[
\langle H(p_k),\mathcal P(H(p_k))\rangle_F
=F(p_k)\ge F(p^\star),
\qquad
\|\mathcal P(H(p_k))\|_{\mathrm{op}}=1.
\]
By Taylor-Lagrange,
\[
\log \calL(W_{k+1})-\log \calL(W_k)
\le-\eta_k F(p^\star)
+\frac{\eta_k^2}{2}\max_i\|H_i\|_*^2.
\]
Since $W_0=0$, $\calL(W_0)=1$ and
$\|W_k\|_{\mathrm{op}}\le\tau_k$.
Using $\min_i\langle W_k,H_i\rangle_F\ge-\log(n\calL(W_k))$
and $\sum_{\ell<k}\eta_\ell^2=o(\tau_k)$, we conclude that
\[
\min_i\langle W_k,H_i\rangle_F
\ge F(p^\star)\tau_k-o(\tau_k).
\]
Consequently, the margin of $W_k/\|W_k\|_{\mathrm{op}}$
converges to $F(p^\star)$. Compactness of the operator-norm
unit ball and uniqueness of its max-margin solution give
the claimed directional convergence.
\end{proof}

\begin{corollary}[Generalization regimes of $\SpecGD$]
\label{cor:specgd-risk}
Suppose that Assumption~\ref{ass:generalization-regime} holds,
with $c_0$ sufficiently small and $C_0$ sufficiently large,
depending only on $K,r,\rho$.
Under the initialization and stepsize conditions of Proposition~1,
there exist universal constants $c,C>0$ such that, with
probability at least $1-\delta$, $\SpecGD$ converges in direction
to $W_{\SpecGD}^\star$ and the following implications hold
simultaneously for every $\eta\in(0,1/2)$:
\begin{itemize}
\item If $\Theta_{\SpecGD}\le c\eta$, then
\[
\left|R(W_{\SpecGD}^\star)-\frac12\right|\le\eta.
\]
\item If $\Theta_{\SpecGD}\ge C\sqrt{\log(1/\eta)}$, then
\[
R(W_{\SpecGD}^\star)\le\eta.
\]
\end{itemize}
Moreover, the iterates eventually interpolate the observed labels,
and $R(W_k)\to R(W_{\SpecGD}^\star)$.
\end{corollary}

\begin{proof}
As in the preceding analyses, we establish
\begin{equation}
c_*\Theta_{\SpecGD}
\le T(W_{\SpecGD}^\star)
\le C_*\Theta_{\SpecGD}
\label{eq:specgd-margin-comparison}
\end{equation}
with probability at least $1-\delta$, for universal
constants $c_*,C_*>0$.

\medskip
\noindent\textit{Column Gram matrices.}
As in the GD analysis, the signal-strength window implies
$h_\delta\le d\le m$, $d/m\le c_0/C_0$, and
$n\|S\|_F^2/(\lambda^2m)\le c_0$.
Applying \eqref{eq:gaussian-column-concentration} of
Lemma~\ref{lem:gaussian-column} with $L=A$ and
$t=\log(8/\delta)$ gives, with probability at least $1-\delta/4$,
\[
\sup_{\|u\|_2=1}
\left\|\frac{Z(u)^\top AZ(u)}m-I_d\right\|_{\mathrm{op}}
\le C_K\sqrt{\frac dm}.
\]
Let $S=U_S\Sigma_SV_S^\top$ be a compact singular value
decomposition. Apply \eqref{eq:gaussian-projected-operator}
with $L=A^{1/2}U_SU_S^\top A^{1/2}$ and the same value of $t$.
Since $\operatorname{tr}(L)\le K\operatorname{rank}(S)\le Kd$
and $\|L\|_{\mathrm{op}}\le K$, we obtain, with probability
at least $1-\delta/4$,
\begin{equation}
\sup_{\|u\|_2=1}\|U_S^\top A^{1/2}Z(u)\|_{\mathrm{op}}
\le C\sqrt{Kd}.
\label{eq:specgd-projected-noise}
\end{equation}
Here the left-hand side equals
$\sup_{\|u\|_2=1}\|L^{1/2}Z(u)\|_{\mathrm{op}}$.
In particular,
\[
\sup_{\|u\|_2=1}
\|B^{-1/2}S^\top A^{1/2}Z(u)\|_{\mathrm{op}}
\le C_K\|S\|_F\sqrt d.
\]
Using
$Y(u)=A^{1/2}Z(u)+\lambda^{-1}(\xi^\top u)SB^{-1/2}$
and $|\xi^\top u|\le\sqrt n$ for unit $u$, expansion of
$Y(u)^\top Y(u)$ therefore gives
\begin{equation}
\begin{aligned}
\varepsilon
&\le C_K\left(
\sqrt{\frac dm}
+\frac{\sqrt{nd}\|S\|_F}{\lambda m}
+\frac{n\|S\|_F^2}{\lambda^2m}\right)\le C_K\left(
\sqrt{\frac dm}
+\frac{n\|S\|_F^2}{\lambda^2m}\right)
\le\frac{\mu}{16}.
\end{aligned}
\label{eq:specgd-column-error}
\end{equation}
The second inequality uses
$\sqrt{nd}\|S\|_F/(\lambda m)
\le\sqrt{c_0}\sqrt{d/m}$, and the last follows by choosing
$c_0$ sufficiently small and $C_0$ sufficiently large.
Thus Lemma~\ref{lem:specgd-direction} applies on the
intersection of the two events.

\medskip
\noindent\textit{Dual weights.}
Set $u^\star=p^\star/\|p^\star\|_2$ and
$\bar p=\mathbf1/n$. By \eqref{eq:specgd-dual-close},
\[
\sqrt n\|p^\star-\bar p\|_2
\le\frac{\varepsilon}{1-\varepsilon}\le\frac\mu8.
\]
Hoeffding's inequality and the sample-size condition give,
with probability at least $1-\delta/4$,
\[
\left|\frac1n\sum_{i=1}^n\xi_i-\mu\right|\le\frac\mu8.
\]
As in the GD proof, these two bounds imply
\begin{equation}
\frac\mu2\sqrt n
\le a^\star:=\xi^\top u^\star
\le2\mu\sqrt n.
\label{eq:specgd-weighted-labels}
\end{equation}

\medskip
\noindent\textit{Spectral normalization.}
Since the polar factor is invariant under positive rescaling,
$W_{\SpecGD}^\star=\mathcal P(H(u^\star))$.
Define the positive definite matrix $D=\left(\frac{H(u^\star)^\top H(u^\star)}{\lambda^2m}\right)^{-1/2}
\in\mathbb R^{d\times d}.$
Then
\begin{equation}
W_{\SpecGD}^\star
=\frac1{\lambda\sqrt m}H(u^\star)D
=\frac{a^\star}{\lambda\sqrt m}SD
+\frac1{\sqrt m}A^{1/2}Z(u^\star)B^{1/2}D.
\label{eq:specgd-factorization}
\end{equation}
By \eqref{eq:specgd-isometry},
$(1-\varepsilon)B\preceq D^{-2}\preceq(1+\varepsilon)B$.
Order reversal of the inverse square root, and congruence
by $D$, respectively, give
\begin{equation}
\begin{aligned}
(1+\varepsilon)^{-1/2}B^{-1/2}
&\preceq D\preceq(1-\varepsilon)^{-1/2}B^{-1/2},\\
\frac{I_d}{1+\varepsilon}
&\preceq DBD\preceq\frac{I_d}{1-\varepsilon}.
\end{aligned}
\label{eq:specgd-normalization-bounds}
\end{equation}

\medskip
\noindent\textit{Signal score.}
On the projected-noise event \eqref{eq:specgd-projected-noise},
\[
\begin{aligned}
\|S^\top A^{1/2}Z(u^\star)\|_*
&\le\|S\|_*\|U_S^\top A^{1/2}Z(u^\star)\|_{\mathrm{op}}\le C\sqrt{Kr}\,\|S\|_F\sqrt d.
\end{aligned}
\]
Here we used $\|S\|_*\le\sqrt r\|S\|_F$.
The exact signal score is
\[
\langle W_{\SpecGD}^\star,S\rangle_F
=\frac{a^\star}{\lambda\sqrt m}\operatorname{tr}(S^\top SD)
+\frac1{\sqrt m}
\operatorname{tr}\bigl(S^\top A^{1/2}Z(u^\star)B^{1/2}D\bigr).
\]
By \eqref{eq:specgd-normalization-bounds},
\[
(1+\varepsilon)^{-1/2}\|SB^{-1/4}\|_F^2
\le\operatorname{tr}(S^\top SD)
\le(1-\varepsilon)^{-1/2}\|SB^{-1/4}\|_F^2,
\]
and $\|B^{1/2}D\|_{\mathrm{op}}\le(1-\varepsilon)^{-1/2}$.
Operator--nuclear norm duality therefore gives
\[
\begin{aligned}
&\frac{\lambda
\left|\operatorname{tr}\bigl(
S^\top A^{1/2}Z(u^\star)B^{1/2}D\bigr)\right|}
{\mu\sqrt n\|SB^{-1/4}\|_F^2}\le\frac{C_{K,r}}\mu
\sqrt{\frac{\lambda^2d}{n\|S\|_F^2}}
\le\frac{C_{K,r}}{\mu\sqrt{C_0}}\le\frac18.
\end{aligned}
\]
We used $\|SB^{-1/4}\|_F^2\ge K^{-1/2}\|S\|_F^2$
and the lower signal-strength bound.
Together with \eqref{eq:specgd-weighted-labels} and
$\varepsilon\le1/16$, this yields
\begin{equation}
\frac{\mu\sqrt n}{4\lambda\sqrt m}\|SB^{-1/4}\|_F^2
\le\langle W_{\SpecGD}^\star,S\rangle_F
\le\frac{3\mu\sqrt n}{\lambda\sqrt m}\|SB^{-1/4}\|_F^2.
\label{eq:specgd-signal-score}
\end{equation}

\medskip
\noindent\textit{Test-noise norm.}
Apply Lemma~\ref{lem:gaussian-column} with $L=A^2$ and
$t=\log(8/\delta)$. Using the spectral bounds,
$\operatorname{tr}(A^2)\ge m$, and $n+t\le d$, we obtain,
with probability at least $1-\delta/4$,
\[
\sup_{\|u\|_2=1}
\left\|\frac{Z(u)^\top A^2Z(u)}{\operatorname{tr}(A^2)}
-I_d\right\|_{\mathrm{op}}
\le C_K\sqrt{\frac dm}\le\frac14.
\]
Moreover, \eqref{eq:specgd-normalization-bounds} and
$\operatorname{tr}(B)=d$ imply
\[
\frac d{1+\varepsilon}
\le\|B^{1/2}DB^{1/2}\|_F^2
=\operatorname{tr}(BDBD)
\le\frac d{1-\varepsilon}.
\]
Taking traces against the positive semidefinite matrix
$(B^{1/2}DB^{1/2})^2$ gives
\[
\frac{3d\operatorname{tr}(A^2)}{4m(1+\varepsilon)}
\le
\left\|\frac1{\sqrt m}AZ(u^\star)B^{1/2}DB^{1/2}\right\|_F^2
\le\frac{5d\operatorname{tr}(A^2)}{4m(1-\varepsilon)}.
\]
The signal contribution satisfies
\[
\begin{aligned}
&\frac{|a^\star|\|A^{1/2}SD B^{1/2}\|_F}
{\lambda\sqrt{d\operatorname{tr}(A^2)}}\le
\sqrt{\frac{n\|A^{1/2}S\|_F^2}
{\lambda^2d\operatorname{tr}(A^2)(1-\varepsilon)}}
\le\sqrt{\frac{Kc_0}{d(1-\varepsilon)}}\le\frac14.
\end{aligned}
\]
Using
\[
A^{1/2}W_{\SpecGD}^\star B^{1/2}
=\frac{a^\star}{\lambda\sqrt m}A^{1/2}SD B^{1/2}
+\frac1{\sqrt m}AZ(u^\star)B^{1/2}DB^{1/2},
\]
the triangle inequality yields
\begin{equation}
\frac12\sqrt{\frac{d\operatorname{tr}(A^2)}m}
\le\|A^{1/2}W_{\SpecGD}^\star B^{1/2}\|_F
\le2\sqrt{\frac{d\operatorname{tr}(A^2)}m}.
\label{eq:specgd-test-noise}
\end{equation}

\medskip
\noindent\textit{Margin comparison and risk bounds.}
Combining \eqref{eq:specgd-signal-score} and
\eqref{eq:specgd-test-noise} gives
\[
\frac{\mu\sqrt n\|SB^{-1/4}\|_F^2}
{8\lambda^2\sqrt{d\operatorname{tr}(A^2)}}
\le T(W_{\SpecGD}^\star)
\le\frac{6\mu\sqrt n\|SB^{-1/4}\|_F^2}
{\lambda^2\sqrt{d\operatorname{tr}(A^2)}}.
\]
Furthermore,
\[
0\le\frac{\mu^2n\|A^{1/2}S\|_F^2}
{\lambda^2d\operatorname{tr}(A^2)}
\le\frac{Kn\|S\|_F^2}{\lambda^2md}
\le\frac{Kc_0}{d}\le1.
\]
Thus the definition of $\Theta_{\SpecGD}$ in
\eqref{eq:snr-specgd-main} gives
\[
\Theta_{\SpecGD}
\le\frac{\mu\sqrt n\|SB^{-1/4}\|_F^2}
{\lambda^2\sqrt{d\operatorname{tr}(A^2)}}
\le\sqrt2\,\Theta_{\SpecGD}.
\]
This proves \eqref{eq:specgd-margin-comparison}, for example
with $c_*=1/8$ and $C_*=6\sqrt2$.
The column-noise, projected-noise, label, and test-noise events
have total failure probability at most $\delta$.

On their intersection, $T(W_{\SpecGD}^\star)>0$.
Using $R(W)=\Phi(-T(W))$,
$|\Phi(-x)-1/2|\le |x|/\sqrt{2\pi}$, and
$\Phi(-x)\le e^{-x^2/2}$ for $x\ge0$, we obtain
\[
\Theta_{\SpecGD}\le\frac{\sqrt{2\pi}}{C_*}\eta
\quad\Longrightarrow\quad
\left|R(W_{\SpecGD}^\star)-\frac12\right|\le\eta,
\]
and
\[
\Theta_{\SpecGD}\ge\frac{\sqrt2}{c_*}\sqrt{\log(1/\eta)}
\quad\Longrightarrow\quad R(W_{\SpecGD}^\star)\le\eta.
\]

Finally, Lemma~\ref{lem:specgd-direction} gives directional
convergence to $W_{\SpecGD}^\star$, whose training margins
are strictly positive. Hence the iterates eventually interpolate.
Since $A,B\succ0$, the risk is continuous away from zero, and
positive scale invariance yields
\[
R(W_k)
=R\left(\frac{W_k}{\|W_k\|_{\mathrm{op}}}\right)
\longrightarrow R(W_{\SpecGD}^\star).
\]\end{proof}

\subsection{Analysis of $\SpecGDr$}
\label{app:analysis_specgdr}

We apply Proposition~\ref{prop:specgdr-direction} after verifying
its Gram and conditioning assumptions. We then control the
equilibrium weights and estimate the signal score and test-noise
norm of the limiting classifier.

\begin{proof}[Proof of Theorem~\ref{thm:generalization} for $\SpecGDr$]
Recall that $\mu=1-2\rho$ and $h_\delta=n+\log(64m/\delta)$.
We prove
\begin{equation}
c_*\Theta_{\SpecGDr}
\le T(W_{\SpecGDr}^\star)
\le C_*\Theta_{\SpecGDr},
\label{eq:specgdr-margin-comparison}
\end{equation}
on an event of probability at least $1-\delta$, for universal
constants $c_*,C_*>0$.

\paragraph{Normalization Gram matrices.}
The signal-strength window in
Assumption~\ref{ass:generalization-regime} implies
\[
\frac dm\le\frac{c_0}{C_0},
\qquad
\frac{h_\delta^2}{d}\le\frac{c_0}{C_0},
\qquad
\frac{n\|S\|_F^2}{\lambda^2m}\le c_0.
\]
In particular, $h_\delta\le d\le m$ when $c_0\le C_0$.
The concentration argument leading to
\eqref{eq:specgd-column-error}, with deviation parameter
$\log(32/\delta)$ in each of its two Gaussian estimates, gives,
with probability at least $1-\delta/8$,
\[
\sup_{\|u\|_2=1}
\left\|
\frac{Y(u)^\top Y(u)}m-I_d
\right\|_{\mathrm{op}}
\le C_K\left(
\sqrt{\frac dm}
+\frac{n\|S\|_F^2}{\lambda^2m}
\right).
\]

Recall that $Y_i=\lambda^{-1}\xi_iSB^{-1/2}+A^{1/2}Z_i$ where $\xi_i=\widetilde y_i y_i,$
and, as in the preceding analyses, the observed label signs
have been absorbed into the Gaussian matrices $Z_i$.
Apply Lemma~\ref{lem:gaussian-gram} with $A$ replaced by
$a_je_je_j^\top$, $B$ by $I_d$, $S$ by
$\lambda^{-1}e_je_j^\top SB^{-1/2}$, and
$t=\log(16m/\delta)$, where $e_j$ is the $j$th standard
basis vector of $\mathbb R^m$.
Expanding the row Gram matrices as in the $\GDr$ analysis
and taking a union bound over $j\in[m]$ gives, with
probability at least $1-\delta/8$,
\[
\begin{aligned}
\sup_{\|u\|_2=1}\max_{j\in[m]}
\left|
\frac{\|Y(u)_{j,:}\|_2^2}{da_j}-1
\right|&\le C_K\left(
\sqrt{\frac{h_\delta}{d}}
+\frac{h_\delta}{d}
+\max_{j\in[m]}
\frac{n\|(SB^{-1/2})_{j,:}\|_2^2}{\lambda^2a_jd}
\right)\\
&\le C_K\left(
\sqrt{\frac{h_\delta}{d}}
+\frac{n\|S\|_F^2}{\lambda^2m}
\right).
\end{aligned}
\]
The last inequality uses $h_\delta\le d$, the covariance
bounds, and the row-energy condition, which give
\[
\max_{j\in[m]}
\frac{n\|(SB^{-1/2})_{j,:}\|_2^2}{\lambda^2a_jd}
\le
\frac{K^2n}{\lambda^2d}
\max_{j\in[m]}\|S_{j,:}\|_2^2
\le
\frac{K^2n\|S\|_F^2}{\lambda^2m}.
\]
Thus, with probability at least $1-\delta/4$, the two Gram
bounds in Proposition~\ref{prop:specgdr-direction} hold with
\begin{equation}
\varepsilon
=C_K\left(
\sqrt{\frac dm}
+\sqrt{\frac{h_\delta}{d}}
+\frac{n\|S\|_F^2}{\lambda^2m}
\right).
\label{eq:specgdr-gram-error}
\end{equation}
The bounds extend to every $u\in\mathbb R^n$ by homogeneity.

\paragraph{Weighted sample Gram matrix.}
Apply Lemma~\ref{lem:gaussian-gram} with $A^{1/2}$ and
$B^{1/2}$ in place of $A$ and $B$,
$A^{-1/4}SB^{-1/4}$ in place of $S$, and
$t=\log(8/\delta)$.
Its two conclusions hold simultaneously with probability
at least $1-\delta/4$.
Since $\widetilde H_i
=\xi_i A^{-1/4}SB^{-1/4}
+\lambda A^{1/4}Z_iB^{1/4},$
and $\left\langle
A^{-1/4}SB^{-1/4},A^{1/4}Z_iB^{1/4}
\right\rangle_F
=\langle S,Z_i\rangle_F,$
the same expansion as in the GD analysis gives
\begin{equation}
\begin{aligned}
e_K
&:=\left\|
\frac{K_{\mathrm r}}
{\lambda^2\operatorname{tr}(A^{1/2})
          \operatorname{tr}(B^{1/2})}
-I_n
\right\|_{\mathrm{op}}\le C_K\left(
\sqrt{\frac{h_\delta}{md}}
+\frac{h_\delta}{md}
+\frac{n\|S\|_F^2}{\lambda^2md}
\right).
\end{aligned}
\label{eq:specgdr-sample-gram}
\end{equation}
Indeed, the centered noise Gram matrix has quadratic
variance scale $\operatorname{tr}(A)\operatorname{tr}(B)=md$,
while
\[
\operatorname{tr}(A^{1/2})
\operatorname{tr}(B^{1/2})\ge\frac{md}{K},
\qquad
\|A^{-1/4}SB^{-1/4}\|_F^2\le K\|S\|_F^2.
\]
The normalized signal--noise cross term is bounded by
\[
C_K\frac{\|S\|_F\sqrt{nh_\delta}}{\lambda md}
\le C_K\left(
\frac{n\|S\|_F^2}{\lambda^2md}
+\frac{h_\delta}{md}
\right),
\]
and is therefore absorbed into
\eqref{eq:specgdr-sample-gram}.
On the same event, the linear-form bound gives
\begin{equation}
\sup_{\|u\|_2=1}|\langle S,Z(u)\rangle_F|
\le C\|S\|_F\sqrt{h_\delta}.
\label{eq:specgdr-linear-noise}
\end{equation}

By the dimension and signal-strength bounds above,
choosing $c_0$ sufficiently small and $C_0$ sufficiently
large ensures
\[
e_K\le\frac12,
\qquad
\varepsilon\le\frac1{16},
\qquad
\varepsilon\sqrt{\kappa_{\mathrm r}}
\le
\varepsilon\sqrt{\frac{1+e_K}{1-e_K}}
\le\frac1{64}.
\]
On the intersection of the two events constructed so far,
which has probability at least $1-\delta/2$,
Proposition~\ref{prop:specgdr-direction} therefore applies.
Let $p^\star$ denote the solution of the variational inequality and set
\[
W_{\SpecGDr}^\star
:=\mathcal R\bigl(\mathcal P(H(p^\star))\bigr).
\]
Under the assumed initialization and stepsize conditions,
$W_k/\tau_k\to W_{\SpecGDr}^\star$.
In the remainder of the proof, we use the matrices $E(p)$
and $M(p)$ defined in the proof of
Proposition~\ref{prop:specgdr-direction}.

\paragraph{Characterization of $p^\star$.}
We show that $p^\star$ is close to $\bar p=\mathbf1/n$.
Recall that $F(p)=\lambda\sqrt d\,\|p\|_2g(p)$ and $\widetilde H(u)=\sum_{i=1}^n u_i\widetilde H_i
=A^{-1/4}H(u)B^{-1/4}.$
By \eqref{eq:specgdr-field-factorization},
\[
F_i(p)
=\langle\widetilde H_i,
E(p)\widetilde H(p)M(p)\rangle_F,
\qquad
(K_{\mathrm r}p)_i
=\langle\widetilde H_i,\widetilde H(p)\rangle_F.
\]
The bounds in \eqref{eq:specgdr-factor-bounds} imply
\[
\begin{aligned}
&\|E(p)\widetilde H(p)M(p)-\widetilde H(p)\|_F\le
\bigl(
\|E(p)-I_m\|_{\mathrm{op}}\|M(p)\|_{\mathrm{op}}
+\|M(p)-I_d\|_{\mathrm{op}}
\bigr)\|\widetilde H(p)\|_F\le C\varepsilon\|\widetilde H(p)\|_F.
\end{aligned}
\]
Consequently, for every $u\in\mathbb R^n$ with $\|u\|_2=1$,
\[
\begin{aligned}
|\langle u,F(p)-K_{\mathrm r}p\rangle|
&=
\left|
\left\langle
\widetilde H(u),
E(p)\widetilde H(p)M(p)-\widetilde H(p)
\right\rangle_F
\right|\le
C\varepsilon\|\widetilde H(u)\|_F
\|\widetilde H(p)\|_F\le
C\varepsilon\lambda_{\max}(K_{\mathrm r})\|p\|_2,
\end{aligned}
\]
where the last inequality uses
$\|\widetilde H(u)\|_F^2=u^\top K_{\mathrm r}u$.
Taking the supremum over unit vectors $u$ and setting
$p=\bar p$ gives
\[
\|F(\bar p)-K_{\mathrm r}\bar p\|_2
\le
\frac{C\varepsilon\lambda_{\max}(K_{\mathrm r})}{\sqrt n}.
\]
Together with \eqref{eq:specgdr-sample-gram} and $e_K\le1/2$,
this yields
\begin{equation}
\left\|
\frac{F(\bar p)}
{\lambda^2\operatorname{tr}(A^{1/2})
          \operatorname{tr}(B^{1/2})}
-\bar p
\right\|_2
\le\frac{C(\varepsilon+e_K)}{\sqrt n}.
\label{eq:specgdr-field-approximation}
\end{equation}

Since $F(p^\star)$ is a positive multiple of $g(p^\star)$,
the variational inequality gives
$\langle F(p^\star),p^\star-\bar p\rangle\le0$.
Using \eqref{eq:specgdr-strong-monotonicity},
\eqref{eq:specgdr-sample-gram}, and
$\langle\bar p,p^\star-\bar p\rangle=0$, we obtain
\[
\begin{aligned}
\frac{1-e_K}{2}\|p^\star-\bar p\|_2^2
&\le
\frac{
\langle F(p^\star)-F(\bar p),p^\star-\bar p\rangle
}{
\lambda^2\operatorname{tr}(A^{1/2})
         \operatorname{tr}(B^{1/2})
}\\
&\le
\left\|
\frac{F(\bar p)}
{\lambda^2\operatorname{tr}(A^{1/2})
          \operatorname{tr}(B^{1/2})}
-\bar p
\right\|_2
\|p^\star-\bar p\|_2\\
&\le
\frac{C(\varepsilon+e_K)}{\sqrt n}
\|p^\star-\bar p\|_2.
\end{aligned}
\]
Since $e_K\le1/2$, it follows that
\begin{equation}
\sqrt n\,\|p^\star-\bar p\|_2
\le C(\varepsilon+e_K)
\le\frac\mu8,
\label{eq:specgdr-equilibrium-weights}
\end{equation}
after choosing the constants in
Assumption~\ref{ass:generalization-regime} appropriately.

Hoeffding's inequality and the sample-size condition give,
with probability at least $1-\delta/4$,
\[
\left|\frac1n\sum_{i=1}^n\xi_i-\mu\right|\le\frac\mu8.
\]
Combining this with
$|\xi^\top(p^\star-\bar p)|
\le\sqrt n\,\|p^\star-\bar p\|_2$ yields
\[
\frac{3\mu}{4}\le\xi^\top p^\star\le\frac{5\mu}{4},
\qquad
\frac1{\sqrt n}\le\|p^\star\|_2
\le\frac{1+\mu/8}{\sqrt n}.
\]
Thus, setting $u^\star=p^\star/\|p^\star\|_2$, we obtain
\begin{equation}
\frac\mu2\sqrt n
\le a^\star:=\xi^\top u^\star
\le2\mu\sqrt n.
\label{eq:specgdr-weighted-labels}
\end{equation}

\paragraph{Signal score.}
Write $\widetilde S=A^{-1/4}SB^{-1/4}$.
The representation of the update established in the proof
of Proposition~\ref{prop:specgdr-direction} gives
\[
W_{\SpecGDr}^\star
=
\frac1{\lambda\sqrt d}
A^{-1/4}E(p^\star)\widetilde H(u^\star)
M(p^\star)B^{-1/4}.
\]
Substituting
$\widetilde H(u^\star)
=a^\star\widetilde S+\lambda A^{1/4}Z(u^\star)B^{1/4}$
and using that $A$ and $E(p^\star)$ commute, we obtain
\begin{equation}
\begin{aligned}
\lambda\sqrt d\,
\langle W_{\SpecGDr}^\star,S\rangle_F
={}&
a^\star\langle\widetilde S,
E(p^\star)\widetilde S M(p^\star)\rangle_F+
\lambda\langle S,
E(p^\star)Z(u^\star)B^{1/4}
M(p^\star)B^{-1/4}\rangle_F.
\end{aligned}
\label{eq:specgdr-signal-decomposition}
\end{equation}
The eigenvalue bounds for $E$ and $M$ established in that
proof imply, for $\varepsilon\le1/16$,
\[
\frac34\|\widetilde S\|_F^2
\le
\langle\widetilde S,
E(p^\star)\widetilde S M(p^\star)\rangle_F
\le
\frac54\|\widetilde S\|_F^2.
\]

Apply \eqref{eq:gaussian-projected-operator} of
Lemma~\ref{lem:gaussian-column} with $L=I_m$ and
$t=\log(8/\delta)$.
With probability at least $1-\delta/4$,
\[
\sup_{\|u\|_2=1}\|Z(u)\|_{\mathrm{op}}\le C\sqrt m,
\]
where we used $m\ge d\ge h_\delta\ge n$.
By \eqref{eq:specgdr-factor-bounds},
\[
\|B^{1/4}M(p)B^{-1/4}-I_d\|_{\mathrm{op}}
\le K^{1/2}\|M(p)-I_d\|_{\mathrm{op}}
\le C_K\varepsilon.
\]
Expanding the noise matrix as
\[
\begin{aligned}
&E(p^\star)Z(u^\star)B^{1/4}M(p^\star)B^{-1/4}=
Z(u^\star)+(E(p^\star)-I_m)Z(u^\star)+
E(p^\star)Z(u^\star)
\bigl(B^{1/4}M(p^\star)B^{-1/4}-I_d\bigr),
\end{aligned}
\]
operator--nuclear norm duality,
$\|S\|_*\le\sqrt r\,\|S\|_F$, and
\eqref{eq:specgdr-linear-noise} give
\[
\begin{aligned}
&\left|
\langle S,E(p^\star)Z(u^\star)B^{1/4}
M(p^\star)B^{-1/4}\rangle_F
\right|\le
|\langle S,Z(u^\star)\rangle_F|
+C_K\varepsilon\|S\|_*\|Z(u^\star)\|_{\mathrm{op}}\le
C_{K,r}\|S\|_F
\left(\sqrt{h_\delta}+\varepsilon\sqrt m\right).
\end{aligned}
\]
Since $\|\widetilde S\|_F^2\ge K^{-1}\|S\|_F^2$, the
absolute noise contribution in
\eqref{eq:specgdr-signal-decomposition}, divided by
$\mu\sqrt n\,\|\widetilde S\|_F^2$, is at most
\[
\begin{aligned}
\frac{C_{K,r}}\mu
\left(
\frac{\lambda^2h_\delta}{n\|S\|_F^2}
+\frac{\lambda^2m\varepsilon^2}{n\|S\|_F^2}
\right)^{1/2}&\le
\frac{C_{K,r}}\mu
\left(
\frac{\lambda^2d}{n\|S\|_F^2}
+\frac{\lambda^2mh_\delta}{nd\|S\|_F^2}
+\frac{n\|S\|_F^2}{\lambda^2m}
\right)^{1/2}\\
&\le
\frac{C_{K,r}}\mu\sqrt{C_0^{-1}+c_0}
\le\frac18.
\end{aligned}
\]
The first inequality uses
\eqref{eq:specgdr-gram-error} and $h_\delta\le d$.
The second follows from the signal-strength bounds in
Assumption~\ref{ass:generalization-regime}, which imply
\[
\frac{\lambda^2d}{n\|S\|_F^2}\le C_0^{-1},
\qquad
\frac{\lambda^2mh_\delta}{nd\|S\|_F^2}
\le(C_0h_\delta)^{-1},
\qquad
\frac{n\|S\|_F^2}{\lambda^2m}\le c_0.
\]
The last inequality holds after choosing $c_0,C_0$
appropriately.
Combining these estimates with
\eqref{eq:specgdr-weighted-labels} gives
\begin{equation}
\begin{aligned}
\frac{\mu\sqrt n}{4\lambda\sqrt d}
\|A^{-1/4}SB^{-1/4}\|_F^2
&\le\langle W_{\SpecGDr}^\star,S\rangle_F\le
\frac{3\mu\sqrt n}{\lambda\sqrt d}
\|A^{-1/4}SB^{-1/4}\|_F^2.
\end{aligned}
\label{eq:specgdr-signal-score}
\end{equation}

\paragraph{Test-noise norm.}
Write $U(p^\star)=\mathcal P(H(p^\star))$.
The row-normalization formula established in the proof of
Proposition~\ref{prop:specgdr-direction} gives
\[
A^{1/2}W_{\SpecGDr}^\star B^{1/2}
=\sqrt{\frac md}\,E(p^\star)U(p^\star)B^{1/2},
\qquad U(p^\star)^\top U(p^\star)=I_d.
\]
Consequently,
\[
\|A^{1/2}W_{\SpecGDr}^\star B^{1/2}\|_F^2
=\frac md\operatorname{tr}\bigl(
BU(p^\star)^\top E(p^\star)^2U(p^\star)
\bigr).
\]
By \eqref{eq:specgdr-leverage} and the definition of $E$,
\[
\frac{1-\varepsilon}{1+\varepsilon}I_m
\preceq E(p^\star)^2
\preceq
\frac{1+\varepsilon}{1-\varepsilon}I_m.
\]
Since $\operatorname{tr}(B)=d$, it follows that
\begin{equation}
m\frac{1-\varepsilon}{1+\varepsilon}
\le
\|A^{1/2}W_{\SpecGDr}^\star B^{1/2}\|_F^2
\le
m\frac{1+\varepsilon}{1-\varepsilon}.
\label{eq:specgdr-test-noise}
\end{equation}
In particular, this norm lies between $\sqrt m/2$ and
$2\sqrt m$.

\paragraph{Margin comparison and risk bounds.}
Combining \eqref{eq:specgdr-signal-score} and
\eqref{eq:specgdr-test-noise} with the definition of
$\Theta_{\SpecGDr}$ in \eqref{eq:snr-specgdr-main} gives
\[
\frac18\Theta_{\SpecGDr}
\le T(W_{\SpecGDr}^\star)
\le6\Theta_{\SpecGDr}.
\]
Thus \eqref{eq:specgdr-margin-comparison} holds with
$c_*=1/8$ and $C_*=6$.
The joint normalization-Gram event, the weighted-Gram
event, the label event, and the Gaussian operator-norm
event each have failure probability at most $\delta/4$.
Their intersection therefore has probability at least
$1-\delta$.

On this event, $T(W_{\SpecGDr}^\star)>0$.
Using $R(W)=\Phi(-T(W))$,
$|\Phi(-x)-1/2|\le |x|/\sqrt{2\pi}$, and
$\Phi(-x)\le e^{-x^2/2}$ for $x\ge0$, we obtain
\[
\Theta_{\SpecGDr}\le\frac{\sqrt{2\pi}}{C_*}\eta
\quad\Longrightarrow\quad
\left|R(W_{\SpecGDr}^\star)-\frac12\right|\le\eta,
\]
and
\[
\Theta_{\SpecGDr}
\ge\frac{\sqrt2}{c_*}\sqrt{\log(1/\eta)}
\quad\Longrightarrow\quad
R(W_{\SpecGDr}^\star)\le\eta.
\]
The event does not depend on $\eta$, so both implications
hold simultaneously for all $\eta\in(0,1/2)$.

Finally, Proposition~\ref{prop:specgdr-direction} gives
$W_k/\tau_k\to W_{\SpecGDr}^\star$.
Its proof also establishes that
$\|W_{\SpecGDr}^\star\|_F=\sqrt m$ and that all training
margins of $W_{\SpecGDr}^\star$ are strictly positive.
Hence the iterates eventually interpolate the observed labels.
Since $A,B\succ0$, the risk is continuous away from zero
and invariant under positive rescaling, so
\[
R(W_k)=R(W_k/\tau_k)
\longrightarrow R(W_{\SpecGDr}^\star).
\]
\end{proof}

\section{Concentration Inequalities}

In this section, we collect the key concentration inequalities used in the proofs.

\begin{lemma}
\label{lem:gaussian-gram}
Let $Z_1,\ldots,Z_n\in\mathbb R^{m\times d}$ be
independent standard Gaussian matrices. Let
$A\in\mathbb R^{m\times m}$ and
$B\in\mathbb R^{d\times d}$ be
positive semidefinite matrices, and let
$S\in\mathbb R^{m\times d}$.
Define $G_{ij}
=\langle A^{1/2}Z_iB^{1/2},
         A^{1/2}Z_jB^{1/2}\rangle_F.$
For every $t\ge1$, with probability at least $1-2e^{-t}$,
the following inequalities hold simultaneously:
\begin{equation}
\begin{aligned}
&\|G-\operatorname{tr}(A)\operatorname{tr}(B)I_n\|_{\mathrm{op}}\le C\left[
\sqrt{\operatorname{tr}(A^2)\operatorname{tr}(B^2)(n+t)}
+\|A\|_{\mathrm{op}}\|B\|_{\mathrm{op}}(n+t)
\right],
\end{aligned}
\label{eq:gaussian-gram-concentration}
\end{equation}
and
\begin{equation}
\begin{aligned}
&\sup_{\|u\|_2=1}
\left|
\left\langle S,
A^{1/2}Z(u)B^{1/2}\right\rangle_F
\right|\le
C\|A^{1/2}SB^{1/2}\|_F\sqrt{n+t},
\end{aligned}
\label{eq:gaussian-linear-concentration}
\end{equation}
where $Z(u)=\sum_{i=1}^n u_iZ_i$ and $C>0$
is a universal constant.
\end{lemma}

\begin{proof}
\noindent\textit{Gram concentration.}
For any fixed $u\in\mathbb R^n$ with $\|u\|=1$,
the matrix $Z(u)$ has independent standard Gaussian entries.
Note that $u^\top Gu
=\|A^{1/2}Z(u)B^{1/2}\|_F^2$ where $\operatorname{vec}(A^{1/2}Z(u)B^{1/2})
\sim N(0,B\otimes A)$.

Let $(a_j)_{j=1}^m$ and $(b_k)_{k=1}^d$ denote the
eigenvalues of $A$ and $B$, respectively.
Since the eigenvalues of $B\otimes A$ are
$(a_jb_k)_{j,k}$, diagonalizing this covariance matrix
gives
\[
u^\top\bigl(G-\operatorname{tr}(A)
\operatorname{tr}(B)I_n\bigr)u
\overset{d}{=}
\sum_{j=1}^m\sum_{k=1}^d
a_jb_k(g_{jk}^2-1),
\]
where the $g_{jk}$ are independent standard Gaussian variables.
Moreover,
\[
\begin{aligned}
\sum_{j,k}a_jb_k
&=\operatorname{tr}(A)\operatorname{tr}(B),\\
\sum_{j,k}a_j^2b_k^2
&=\operatorname{tr}(A^2)\operatorname{tr}(B^2),\\
\max_{j,k}a_jb_k
&=\|A\|_{\mathrm{op}}\|B\|_{\mathrm{op}}.
\end{aligned}
\]
The weighted chi-square concentration inequality of
\citet[Lemma~1]{laurent2000adaptive} therefore gives,
for every $x>0$,
\begin{equation}
\begin{aligned}
\mathbb P\Bigl(
&\bigl|u^\top
(G-\operatorname{tr}(A)\operatorname{tr}(B)I_n)u
\bigr|>2\sqrt{\operatorname{tr}(A^2)
\operatorname{tr}(B^2)x}
+2\|A\|_{\mathrm{op}}\|B\|_{\mathrm{op}}x
\Bigr)
\le 2e^{-x}.
\end{aligned}
\label{eq:gaussian-gram-fixed}
\end{equation}

Let $\mathcal N$ be a $1/4$-net of the Euclidean unit sphere
in $\mathbb R^n$. By
\citet[Corollary~4.2.11]{vershynin2026high},
such a net can be chosen with $|\mathcal N|\le9^n$.
Moreover, since
$G-\operatorname{tr}(A)\operatorname{tr}(B)I_n$
is symmetric,
\citet[Lemma~4.4.2]{vershynin2026high} gives
\[
\begin{aligned}
&\|G-\operatorname{tr}(A)\operatorname{tr}(B)I_n\|_{\mathrm{op}}\le
2\max_{u\in\mathcal N}
\left|u^\top
(G-\operatorname{tr}(A)\operatorname{tr}(B)I_n)u
\right|.
\end{aligned}
\]
Applying \eqref{eq:gaussian-gram-fixed} with
$x=t+n\log9+\log2$ and taking a union bound,
we obtain, with probability at least $1-e^{-t}$
\[
\begin{aligned}
&\|G-\operatorname{tr}(A)\operatorname{tr}(B)I_n\|_{\mathrm{op}}\le
4\sqrt{\operatorname{tr}(A^2)
\operatorname{tr}(B^2)x}
+4\|A\|_{\mathrm{op}}\|B\|_{\mathrm{op}}x.
\end{aligned}
\]
Since $t\ge1$ and $x\le C(n+t)$, this proves
\eqref{eq:gaussian-gram-concentration}.

\medskip
\noindent\textit{Uniform concentration of the linear functional.}
The random variables $(\langle S,A^{1/2}Z_iB^{1/2}\rangle_F)_{i\in [n]}$
are independent centered Gaussian r.v. with variance $\sigma^2=\|A^{1/2}SB^{1/2}\|_F^2.$
We have
\[
\begin{aligned}
&\sup_{\|u\|_2=1}
|\langle S,A^{1/2}Z(u)B^{1/2}\rangle_F|=
\left(
\sum_{i=1}^n
\langle S,A^{1/2}Z_iB^{1/2}\rangle_F^2
\right)^{1/2}.
\end{aligned}
\]
If $\sigma=0$, the desired bound is immediate.
Otherwise, the square of this supremum divided
by $\sigma^2$ has the $\chi_n^2$ distribution.
The chi-square upper-tail bound of
\citet[Lemma~1]{laurent2000adaptive}
therefore gives
\[
\begin{aligned}
\mathbb P\Bigl(
&\sup_{\|u\|_2=1}
|\langle S,A^{1/2}Z(u)B^{1/2}\rangle_F|>\sigma\sqrt{n+2\sqrt{nt}+2t}
\Bigr)
\le e^{-t}.
\end{aligned}
\]
Since
\[
\sqrt{n+2\sqrt{nt}+2t}
\le\sqrt n+\sqrt{2t}
\le C\sqrt{n+t},
\]
this proves \eqref{eq:gaussian-linear-concentration}
with probability at least $1-e^{-t}$.

Taking a union bound over the two events completes
the proof, with probability at least $1-2e^{-t}$.
\end{proof}

\begin{lemma}
\label{lem:gaussian-column}
Let $Z_1,\ldots,Z_n\in\mathbb R^{m\times d}$ be independent
standard Gaussian matrices, and write $Z(u)=\sum_{i=1}^n u_iZ_i$.
Let $L\in\mathbb R^{m\times m}$ be deterministic and positive
semidefinite. There exists a constant $C>0$, such that for every $t\ge1$, with probability at least
$1-2e^{-t}$, for all $u\in\mathbb R^n$,
\begin{equation}
\begin{aligned}
&\left\|Z(u)^\top LZ(u)
-\operatorname{tr}(L)\|u\|_2^2I_d\right\|_{\mathrm{op}}\le C\left[
\sqrt{\operatorname{tr}(L^2)(n+d+t)}
+\|L\|_{\mathrm{op}}(n+d+t)
\right]\|u\|_2^2.
\end{aligned}
\label{eq:gaussian-column-concentration}
\end{equation}
On the same event,
\begin{equation}
\|L^{1/2}Z(u)\|_{\mathrm{op}}
\le\left[
\sqrt{\operatorname{tr}(L)}
+C\sqrt{\|L\|_{\mathrm{op}}(n+d+t)}
\right]\|u\|_2.
\label{eq:gaussian-projected-operator}
\end{equation}
\end{lemma}

\begin{proof}
For a fixed unit vector $v\in\mathbb R^d$, apply the Gram
bound in Lemma~\ref{lem:gaussian-gram} with $A=L$ and
$B=vv^\top$. Since
\[
\begin{aligned}
&\sup_{\|u\|_2=1}
\left|v^\top Z(u)^\top LZ(u)v-\operatorname{tr}(L)\right|=
\left\|
\bigl(\langle L^{1/2}Z_i v,L^{1/2}Z_j v\rangle\bigr)_{i,j=1}^n
-\operatorname{tr}(L)I_n
\right\|_{\mathrm{op}},
\end{aligned}
\]
this supremum is at most $C\left[
\sqrt{\operatorname{tr}(L^2)(n+x)}
+\|L\|_{\mathrm{op}}(n+x)
\right]$
with probability at least $1-2e^{-x}$.

Choose a $1/4$-net $\mathcal N$ of the unit sphere in
$\mathbb R^d$ with $|\mathcal N|\le9^d$, as in the proof
of Lemma~\ref{lem:gaussian-gram}.
Taking $x=t+d\log9$ and a union bound gives the preceding
estimate simultaneously for all $v\in\mathcal N$,
with failure probability at most $2e^{-t}$.
For any symmetric matrix $M\in\mathbb R^{d\times d}$,
the same net argument gives
\[
\|M\|_{\mathrm{op}}
\le\max_{v\in\mathcal N}|v^\top Mv|
+\tfrac12\|M\|_{\mathrm{op}}.
\]
Apply this inequality to
$M=Z(u)^\top LZ(u)-\operatorname{tr}(L)I_d$ for unit $u$.
Homogeneity then proves
\eqref{eq:gaussian-column-concentration} for every $u$.

Finally,
$\|L^{1/2}Z(u)\|_{\mathrm{op}}^2
=\|Z(u)^\top LZ(u)\|_{\mathrm{op}}$ and
$\operatorname{tr}(L^2)\le\|L\|_{\mathrm{op}}\operatorname{tr}(L)$.
Taking square roots in the resulting upper bound proves
\eqref{eq:gaussian-projected-operator}, after adjusting $C$.
\end{proof}

\end{document}